\pdfoutput=1
\documentclass[10pt,twocolumn,letterpaper]{article}

\usepackage[pagenumbers]{cvpr}      %

\usepackage{multirow}
\usepackage{listings}
\usepackage{tikz}
\usetikzlibrary{arrows.meta,positioning,calc,fit,backgrounds}

\newcommand{\ours}{JunctionAgent\xspace}
\newcommand{\base}{Base agent\xspace}
\newcommand{\probes}{+Probes\xspace}
\newcommand{\twj}{TWJ\xspace}
\newcommand{\bench}{TWJ-Core\xspace}
\newcommand{\abctw}{TWJ-ABC\xspace}
\newcommand{\divbench}{TWJ-Styles\xspace}
\newcommand{\impbench}{TWJ-Curved\xspace}
\newcommand{\ffbench}{TWJ-Twisted\xspace}
\newcommand{\roundbench}{TWJ-Rounds\xspace}%
\newcommand{\oursedge}{JunctionAgent+Edges\xspace}%
\newcommand{\tool}{\texttt{junctions}\xspace}
\newcommand{\mainscan}{\textit{main}\xspace}
\newcommand{\sparsescan}{\textit{sparse}\xspace}
\newcommand{\lowscan}{\textit{low-cost}\xspace}

\newcommand{\st}[1]{\textsf{#1}}

\newcommand{\ci}[3]{$#1$\,{\scriptsize[$#2$,\,$#3$]}}

\renewcommand{\paragraph}[1]{\vspace{\parasep}\noindent\textbf{#1}\hspace{.4em}}
\newlength{\parasep}

\newcommand{\tightspacing}{%
  \setlength{\textfloatsep}{6pt plus 2pt minus 2pt}\setlength{\dbltextfloatsep}{6pt plus 2pt minus 2pt}%
  \setlength{\floatsep}{6pt plus 2pt minus 2pt}\setlength{\dblfloatsep}{6pt plus 2pt minus 2pt}%
  \setlength{\intextsep}{6pt plus 2pt minus 2pt}%
  \setlength{\abovecaptionskip}{3pt}\setlength{\belowcaptionskip}{0pt}\captionsetup{skip=3pt}%
  \setlength{\parasep}{.06em}}

\makeatletter
\def\cvprsubsection{\@startsection{subsection}{2}{\z@}{-7pt plus -1pt minus -1pt}{4pt}{\elvbf}}
\g@addto@macro\normalsize{\setlength{\abovedisplayskip}{3pt plus 1pt minus 1pt}\setlength{\belowdisplayskip}{3pt plus 1pt minus 1pt}%
  \setlength{\abovedisplayshortskip}{1pt plus 1pt}\setlength{\belowdisplayshortskip}{2pt plus 1pt minus 1pt}}
\makeatother
\AtBeginDocument{\tightspacing}

\definecolor{cvprblue}{rgb}{0.21,0.49,0.74}
\usepackage[breaklinks,colorlinks,allcolors=cvprblue]{hyperref}

\title{Where Ribs Meet Walls: Junction Evidence for CAD Agents\\on Partially Scanned Thin-Walled Parts}

\author{Shaocong Dong\\{The Hong Kong University of Science and Technology}\\{\texttt{sdongae@cse.ust.hk}}\and
Xiangjun Gao\\{The Hong Kong University of Science and Technology}\\{\texttt{xgaobq@cse.ust.hk}}\and
Lihe Ding\\{The Chinese University of Hong Kong}\\{\texttt{dl023@ie.cuhk.edu.hk}}\and
Ping Yin\\{Inspur Smart City Technology Co. Ltd}\and
Dan Xu\\{The Hong Kong University of Science and Technology}\\{\texttt{danxu@cse.ust.hk}}}
\makeatletter\def\@author{Shaocong Dong\textsuperscript{1}\quad Xiangjun Gao\textsuperscript{1}\quad Lihe Ding\textsuperscript{2}\quad Ping Yin\textsuperscript{3}\quad Dan Xu\textsuperscript{1}\\[3pt]
{\small \textsuperscript{1}\,The Hong Kong University of Science and Technology}\\[-1pt]
{\small \textsuperscript{2}\,The Chinese University of Hong Kong\qquad \textsuperscript{3}\,Inspur Smart City Technology Co. Ltd}\\[1pt]
{\small\ttfamily \{sdongae, xgaobq, danxu\}@cse.ust.hk, \enspace dl023@ie.cuhk.edu.hk}}\makeatother

\hypersetup{pdftitle={Where Ribs Meet Walls: Junction Evidence for CAD Agents on Partially Scanned Thin-Walled Parts},pdfauthor={Shaocong Dong, Xiangjun Gao, Lihe Ding, Ping Yin, Dan Xu}}
\makeatletter
\patchcmd{\@maketitle}{\vskip .375in}{\vspace*{-15pt}}{}{}
\patchcmd{\@maketitle}{\vspace*{24pt}}{\vspace*{9pt}}{}{}
\makeatother
\begin{document}
\twocolumn[{%
\renewcommand\twocolumn[1][]{#1}%
\maketitle
\vspace{-9mm}
\begin{center}
  \resizebox{0.88\textwidth}{!}{\input{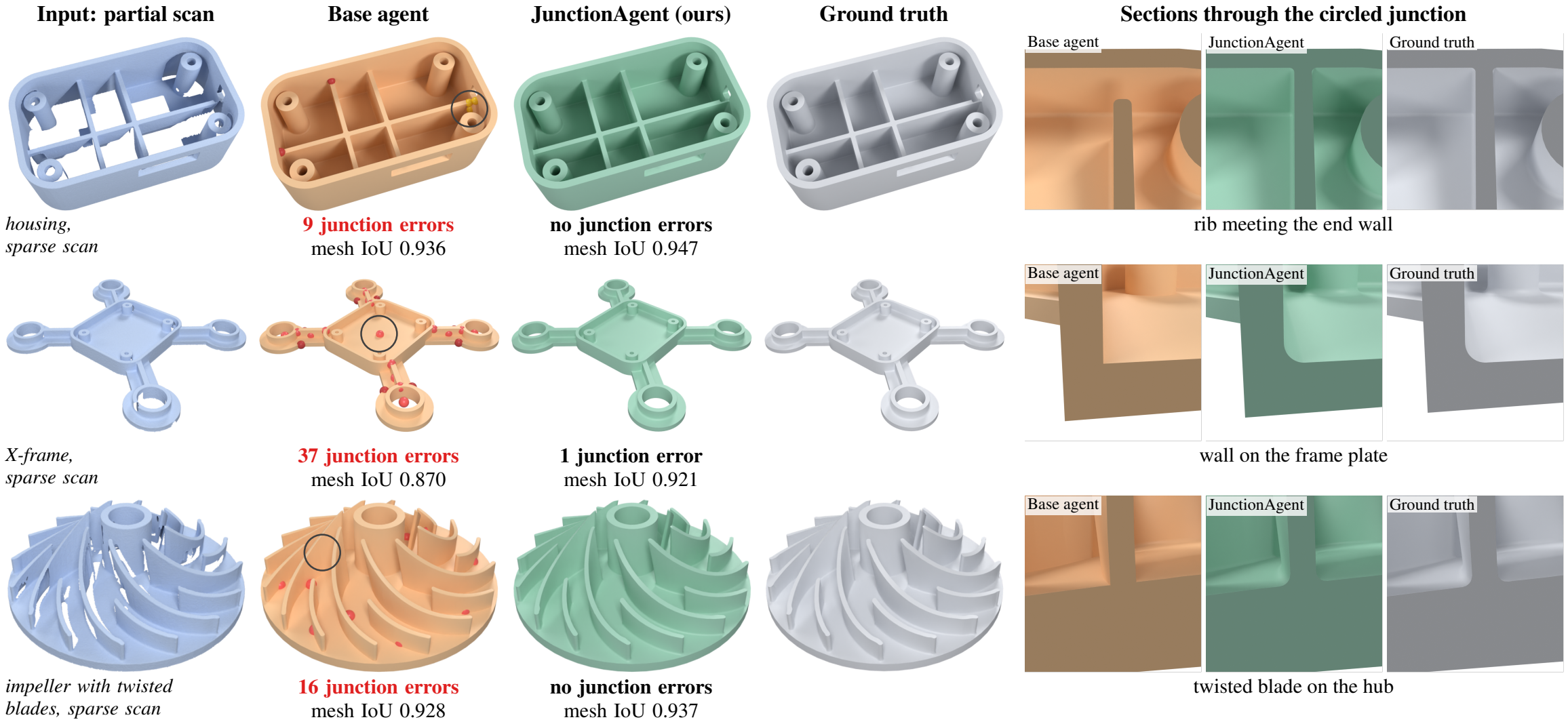}}
  \captionsetup{type=figure}
  \captionof{figure}{\textbf{Editable CAD programs from partial scans of thin-walled parts.} From a scan that lacks
  every surface the scanner could not see (left), a coding agent writes a CadQuery program with named parameters. The
  base agent's models match the scan overall yet get many junctions wrong (dots: junction errors; amber: disconnected,
  red: fillet missing): a rib stops short of the wall it should meet (top), and roots of ribs, walls and twisted blades are
  left sharp where the design is filleted. \ours fixes all but one of them, while
  mesh IoU barely registers the difference (top row: 0.936 vs.\ 0.947). Right: sections through the circled junction:
  a plan section at the rib's end (top) and sections across a root, where the base agent's corner is sharp and the
  design's is filleted. Test parts of \twj, \sparsescan scan, one episode each.}
  \label{fig:teaser}
\end{center}
\vspace{-1mm}
}]
\begin{abstract}
\looseness=-1 Coding agents can now write editable CAD programs for 3D scans, yet on thin-walled parts they get the overall shape
right and the junctions wrong: where walls, ribs and bosses meet, fillets are left sharp, ribs stop short of their
wall, and gussets go missing. Such errors barely change IoU or Chamfer distance, so neither the agent nor standard
benchmarks see them. \ours makes the agent review its model junction by junction and gives it \emph{junction
evidence} for the review: a training-free tool that cuts every junction of the candidate across its seam, compares
it with the scan, and returns one verdict per junction, stating where the scan cannot decide. To measure the effect
we build \twj: thin-walled parts with ground-truth junctions, a virtual scanner, and validated junction metrics. In
paired tests fixed in advance, \ours makes 65\% fewer junction errors than a frontier coding agent on 112 test parts
(615 to 217) and raises the share of models with no junction error from 75\% to 86\%, at similar run time; existing
reconstruction methods reach about 1\%. The gain replicates on new parts and on nine part families written after
the method was frozen. Controls separate the ingredients: generic measurement tools bring no detectable gain, the
review removes the errors, and the evidence saves a quarter of the run time of an agent that reviews on its
own. What such an agent lacks at junctions is neither skill
nor tools, but a pointer to where its feedback is blind.
\end{abstract}

\section{Introduction}
\label{sec:intro}

Turning a scanned part into an editable CAD model is the first step of reverse engineering, repair and redesign.
Learned methods map point clouds to CAD programs~\cite{wu2021deepcad,rukhovich2025cadrecode,kolodiazhnyi2026cadrille,
kabisov2026cadena}, and frontier coding agents scored after each attempt come close to dedicated
systems~\cite{savrasov2026cadfather}. On the clean meshes of standard benchmarks, mostly sketches and extrusions,
overall shape is recovered almost perfectly: the coding agent we build on reaches a mean IoU of 99.9 on
DeepCAD test parts~\cite{wu2021deepcad}.

Many engineering parts are not like that. Housings, ribbed plates, brackets and impellers are \emph{thin-walled}:
walls, ribs, bosses and blades stand on floors, plates and hubs, and they meet at \emph{junctions}, usually rounded by
fillets. Junctions carry the design: a rib that stops short of a wall no longer stiffens it, and a missing fillet
concentrates stress. Junctions are also where scans are worst
(\cref{fig:scanner}): the inside of a housing is seen only through its opening, concave corners fall into the shadow
between projector and camera, the face on the turntable is never seen, and meshing the noisy measurements rounds every
edge, so that a small fillet and a sharp corner look alike.

On partial scans of such parts, existing reconstruction methods rarely recover even the overall structure: the best
gets it right for one scan in five and returns a model that also has no junction error for about one in a hundred
(\cref{tab:baselines,fig:qual}). A frontier coding agent does: for housings, ribbed plates and brackets, every one
of its models has the right structure. Yet about a quarter of them have junction errors: fillets the scan
clearly shows are left sharp, a rib stops short of its wall, a gusset that ties a boss to a wall is left out
(\cref{fig:teaser}); a case study of the same model lists missing root fillets among its errors when reconstructing
from images~\cite{zou2026cadcapabilities}. Global metrics do not register these errors: removing \emph{every}
junction fillet from a ground-truth model leaves its IoU at 0.996 (\cref{sec:metricval}). An agent that iterates on global scores and renderings is thus never led to check its
junctions, and a benchmark that reports only such scores cannot tell a flawed model from a correct one.

We argue that the missing piece is a review at the granularity of the error. \ours tells the agent that global
scores are blind at junctions and that, once the shape is right, it should go through them one by one; and it gives
the agent a tool that does what an engineer would do to check a model against a scan. The tool splits the candidate
solid into thin sheets and the junctions where they meet, cuts each junction across its seam, and compares candidate
and scan in every section: is the corner seen at all, how round does the scan show it, are the walls where the model
has them? The answer is one verdict per junction, honest about the scan. A corner that the scan rounds no more than it rounds truly sharp edges is
reported as \emph{unresolved}, not as consistent, and a junction the scanner did not see as \emph{unseen}. The tool
needs no training and never sees ground truth; the agent decides what to change.

For junction accuracy we build \twj: thin-walled parts with ground-truth junctions from twelve procedural families
and ABC~\cite{koch2019abc}, a virtual scanner, and junction metrics.

Tool and benchmark are both ours, and an agent returns a different model on every run, so a gain could come from
fitting one to the other or from chance. We therefore \emph{pre-registered} the tests~\cite{nosek2018prereg}: before
a test part was run we froze the tool, the prompts and the metric code and wrote down the comparison and its
decision rule; the test parts were then run a fixed number of times, by the base agent and by \ours on the same scans, and every
run counts. What we report is thus
the outcome of a comparison fixed in advance rather than the best of many analyses, and it held again on parts and
part families created after the freeze.

\ours makes 65\% fewer junction errors than the base agent on the 112 test parts (615 to 217) and raises the
share of models with no junction error from 75\% to 86\%, at similar run time. The effect holds on 111 newly generated parts
and on nine families written after the method was frozen: seven further part styles and impellers with curved and
with twisted free-form blades. Generic measurement probes alone bring no detectable gain. An agent that is told to
review its junctions but has to do so without our tool removes the errors too; run side by side with \ours, it takes
about a third more time and fillets most junctions of parts designed without fillets (84\% against 14\%;
\cref{sec:ablation}). Extended to the edges outside junctions, the same evidence cuts the blends the agent leaves out on 96
real parts by a fifth in three registered runs, where junction evidence alone did not help.

\noindent In summary, our contributions are:
\begin{itemize}[leftmargin=*,nosep]
  \item \textbf{A failure mode, measured}: on partial scans of thin-walled parts, a frontier coding agent gets the
  structure right, but a quarter of its models have junction errors that IoU and Chamfer distance do not see,
  mainly because the scans are partial (\cref{sec:metricval,sec:main}).
  \item \textbf{Junction review with junction evidence}: \ours makes the agent review its model junction by
  junction, with a training-free tool that checks every junction against the partial scan and states what the scan
  cannot resolve. It makes 65\% fewer junction errors than the base agent at similar run time, and 58--100\% fewer on three
  test sets of part families written after it was frozen; controls show that the review removes the errors and that
  the evidence makes it faster and less prone to fillet by default (\cref{sec:method,sec:exp}).
  \item \textbf{\twj and junction metrics}: thin-walled parts with junction ground truth, a virtual scanner, metrics
  validated by controlled edits and human checks, and paired tests fixed in advance (\cref{sec:bench,sec:protocol}).
  Benchmark, tool and all per-episode results will be released.
\end{itemize}

\section{Related work}
\label{sec:related}

\paragraph{CAD reconstruction from 3D data.}
Learned methods map point clouds or meshes to sketch--extrude sequences~\cite{wu2021deepcad} or CadQuery
programs~\cite{rukhovich2025cadrecode,kolodiazhnyi2026cadrille}, some iteratively under rendered
overlays~\cite{kabisov2026cadreasoner,kabisov2026cadena}; MiCADangelo~\cite{karadeniz2025micadangelo} fits sketches
in axis-aligned slices, CADFit~\cite{nehme2026cadfit} searches programs by optimization and keeps a fillet only if
it raises IoU, and B-rep methods recover surfaces, edges and corners~\cite{liu2024point2cad,liu2024splitfit}. All
are evaluated with Chamfer distance, IoU and invalidity, sometimes with edge or corner
accuracy~\cite{karadeniz2025micadangelo,liu2024point2cad}; none scores fillets or junction connectivity, and several
cannot represent fillets~\cite{rukhovich2025cadrecode,karadeniz2025micadangelo}. Fillet
recognition~\cite{jiang2025defillet,gao2025filletrec} finds the blends of a given model; we ask whether a
candidate's blends agree with a partial scan.

\paragraph{LLM agents for CAD.}
Tool-augmented vision-language models solve generic CAD tasks~\cite{mallis2025cadassistant}, with cross-sections of
scans among their tools, used qualitatively. Code-generating systems refine CadQuery programs from
verification questions~\cite{alrashedy2025cadcodeverify}, rendered steps~\cite{li2026seekcad}, kernel
measurements~\cite{barkley2026cadsmith}, repair traces~\cite{fan2026tracecad}, design
intent~\cite{zheng2026relicad} or visual iteration~\cite{hu2026itercad}, and
CADFather~\cite{savrasov2026cadfather} coordinates learned and algorithmic proposals with an agent. Their feedback
is global (renders, overlays, scores, kernel validity) or tied to the specification. A case study of the
model we use notes simplified rib transitions and missing root fillets in its reconstructions from
images~\cite{zou2026cadcapabilities}; we measure such errors on partial scans and give the unchanged agent
evidence that is local to each junction, quantitative, and explicit about what the scan can resolve.

\paragraph{Partial observation and benchmarks.}
View2CAD~\cite{noeckel2025view2cad} reconstructs only what a single RGB-D view observes, and CADReasoner simulates
scans with occlusion; we make visibility part of the agent's feedback. Benchmarks built on
DeepCAD~\cite{wu2021deepcad} and Fusion~360 Gallery~\cite{willis2021fusion} are dominated by sketch-and-extrude
shapes~\cite{kabisov2026cadena}; recent ones decompose capabilities~\cite{zhang2026benchcad}, show that rankings
change with the metric~\cite{doris2026cadbench}, or use executable tests~\cite{mallis2026cadtests}. Like
Langerman \etal~\cite{langerman2025metrics}, we validate our metrics with controlled perturbations and human judgment.

\section{Method}
\label{sec:method}

\begin{figure*}[t]
  \centering
  \resizebox{0.9\linewidth}{!}{\input{figures/method_fig}}
  \caption{\textbf{\ours.} Top: the coding agent writes a CadQuery program $P$ for the partial scan $S$ and, when it
  asks, receives the report of the junction tool on its candidate solid $M$ (dashed box). The tool \textbf{1} splits
  $M$ into thin sheets and the junctions where they meet (\cref{sec:graph}), \textbf{2} cuts every junction across its
  seam and compares $M$ with the scan in each section (\cref{sec:sections}; at J19 the scan's corner gap $g$ gives
  $r_\text{scan}\approx2.4$ where $M$ is sharp), and \textbf{3} returns one verdict per junction with its reason
  (\cref{sec:verdicts}). Bottom: a test episode. On its first candidate the tool reports 12 \st{issue} junctions (red
  seams): six corners of the two rib crossings left sharp where the scan shows fillets, and six rib-to-wall seams
  filleted only in part. The agent blends all concave seams, the unseen ones like the seen ones, and submits a model with none; the global score does
  not move.}
  \label{fig:method}
\end{figure*}

\subsection{Task and agent}
\label{sec:agent}

\paragraph{Task.}
The input is a triangle mesh $S$ of a part, here a partial scan. The output is a CadQuery~\cite{cadquery} program $P$
whose solid $M=\mathrm{exec}(P)$ reproduces the part and stays editable: named parameters first, then features
(sketches, extrusions, shells, cuts, patterns, fillets). Nothing but $S$ is given. Parts are scaled to a largest
extent of 200, as in CADENA~\cite{kabisov2026cadena}; lengths below are in these \emph{units} (0.5\% of the part's
size).

\paragraph{Agent.}
We use a frontier coding agent (Codex CLI~\cite{codexcli} with \texttt{gpt-6-astra}) that writes Python files and
calls tools through the Model Context Protocol~\cite{mcp2024}. One run on one scan is an \emph{episode}: 40 minutes
as a disposable OS user that cannot read ground truth. Three configurations share the task description, the model and the budget.
The \textbf{\base} can inspect and render the scan, execute its program, score it against the scan (Chamfer
distance, F-score, overlays) and submit. \textbf{\probes} adds generic scan measurements: planar sections and wall
thicknesses. \textbf{\ours} adds two things. One is a \emph{review instruction}: global scores barely react to
errors at junctions, so once the overall shape is right the agent is to go through the junctions of its model one by
one. The other is the junction tool \tool, which does this review against the scan: the agent calls it, fixes the
junctions it reports as \st{issue}, and decides \st{unseen} and \st{unresolved} junctions from the rest of the
design. \Cref{sec:ablation} separates the two.

\subsection{Junction graph of the candidate}
\label{sec:graph}

The tool works on the candidate's boundary representation, not on its mesh. A \emph{sheet} is a thin feature (wall,
floor, rib, gusset, boss tube): a group of faces paired across a small thickness. A \emph{blend} is a small-radius
face that joins two faces tangentially (a fillet). A \emph{junction} is a place where two sheets meet, either
directly at concave edges (sharp) or through blend faces (filleted); a rib that spans a housing has one junction at
each end. Each junction carries the points of its seam, the thickness $t$ of its thinner sheet and its blend radius
$r$. The same extractor runs on the ground truth for evaluation (\cref{sec:metrics}), so tool and benchmark share one junction definition.

\subsection{Seam sections}
\label{sec:sections}

\paragraph{Sections.}
At five stations along the seam of every junction we cut the candidate and the scan with the plane orthogonal to the
seam (\cref{fig:method}, step 2). In the candidate's section we fit lines to the two walls beyond the blend; they
meet at an apex with opening angle $\gamma$. A station is \emph{seen} when the scan's section passes near the apex.

\paragraph{Fillet radius from a corner gap.}
For two walls meeting at angle $\gamma$ and joined by a circular blend of radius $r$, the blend lies at distance
$g=r\,(1/\sin(\gamma/2)-1)$ from the walls' virtual corner, measured along the bisector. We refit both walls on the
scan's section, intersect them, measure $g$ and invert:
\begin{equation}
  r_\text{scan} = \frac{g}{1/\sin(\gamma/2)-1}.
  \label{eq:radius}
\end{equation}
The distance between the scan's and the candidate's walls gives a wall offset; both are medians over the seen
stations.

\paragraph{How round is ``sharp'' in this scan?}
Meshing a scan rounds even truly sharp edges. We measure this blur by applying \cref{eq:radius} at the candidate's
sharp \emph{convex} edges, which a CAD model does not fillet by accident, and treat any radius below a threshold
$\tau$ slightly above their typical reading (0.85--0.9 units here) as indistinguishable from sharp. As a
\emph{local misfit}, the 95th-percentile scan-to-candidate distance near the seam is compared with that of the
whole scan.

\subsection{Verdicts}
\label{sec:verdicts}

Each junction receives one status and, for an \st{issue}, a reason the agent can act on (exact rules and the
agent's instructions: \cref{sec:supp-method}):
\begin{itemize}[leftmargin=*,nosep]
  \item \st{issue}: the scan contradicts the candidate. It shows a fillet ($r_\text{scan}>\tau$) where the candidate
  is sharp, or one more than twice as large; every seen section shows far less than the candidate's fillet; the walls
  are offset; or the local misfit stands out from the part's. A seam filleted only in part is also an issue,
  whatever the scan shows.
  \item \st{unresolved}: the corner is seen, but $r_\text{scan}\le\tau$ while the candidate is sharp or has a small
  fillet. The scan cannot tell these apart, and the report says so instead of calling the corner consistent.
  \item \st{ok}: seen at most stations with none of the above; \st{partial}: seen at few; \st{unseen}: seen at none.
\end{itemize}
The rules are asymmetric on purpose: one section suffices as evidence that a fillet is \emph{missing}, while
evidence \emph{against} a fillet the candidate has must come from all visible sections, since a single section can
underestimate a radius.

\paragraph{Scan-side flags.}
Two checks look for what the junction graph cannot contain because the candidate lacks it: \emph{unexplained scan
regions}, clusters of scan surface far from the candidate, with their size and whether material is missing or
extra; and \emph{near-miss gaps}, sheets that nearly touch without forming a junction, \eg a rib stopping short of
a wall.

\paragraph{Report.}
The agent receives a table of junctions sorted by status with radii, seen stations and reasons, the flags, an overview
image and section plots of the issues. The tool is deterministic; a call takes 6\,s in the median.

\section{\twj: a benchmark for junction accuracy}
\label{sec:bench}

\subsection{Parts}
\label{sec:parts}

\begin{figure*}[t]
  \centering
  \resizebox{0.87\linewidth}{!}{\input{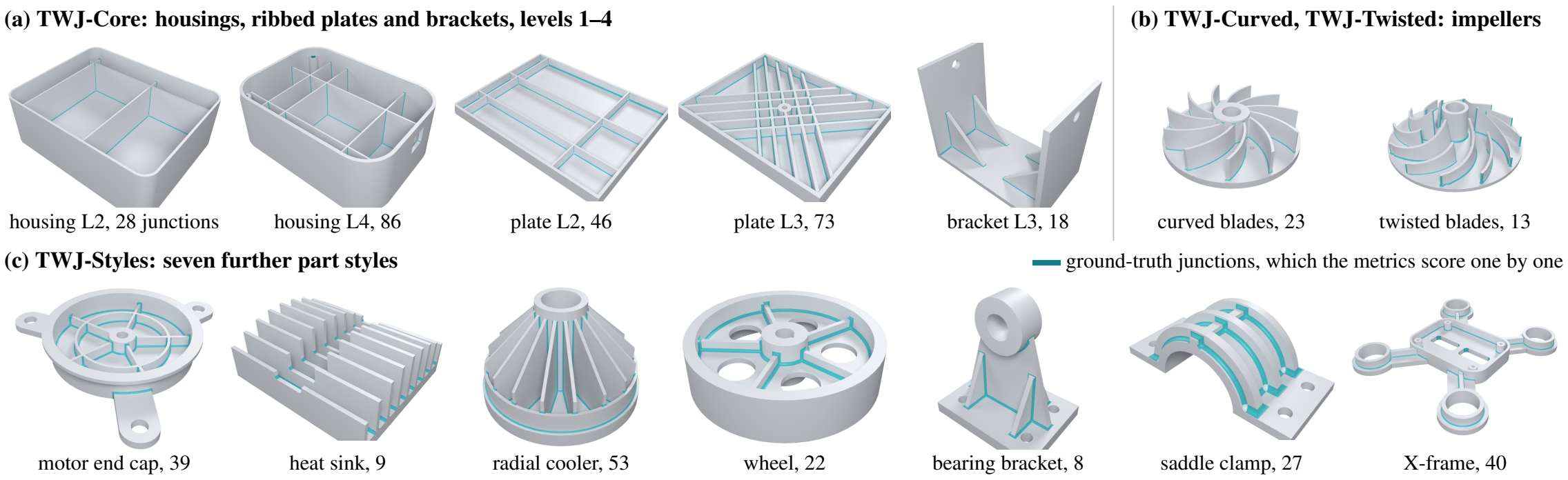}}
  \caption{\textbf{Benchmark parts and their junctions.} Test parts of \bench (a) and of the nine families written
  after the method was frozen (b, c), with the junctions of the ground truth highlighted: the fillets and sharp
  concave edges where two thin sheets meet, which the junction metrics score one by one (number of junctions below
  each part).}
  \label{fig:bench}\label{fig:div}
\end{figure*}

\twj (thin-walled junctions) has five subsets (\cref{tab:data,fig:bench}). Procedural parts come from parameterised
CadQuery programs, like other procedural CAD data~\cite{rukhovich2025cadrecode,elistratov2026cadevolve}, and their
junction graphs from the extractor of \cref{sec:graph}.

\paragraph{\bench}
is the subset the tool was developed on. It has three families at four levels of complexity: \emph{housings}
(shelled boxes with internal ribs and, from level~3, screw bosses and gussets), \emph{ribbed plates} (rib grids,
diagonal and radial patterns around a boss) and \emph{brackets}. Dimensions, thicknesses, layouts and fillet radii
are sampled per part; in half of the parts the radius differs between groups of junctions. The tool was built on a
development split of 40 parts; the test split has 112, and a second held-out split of 111 was generated after the
test.

\paragraph{New families.}
\looseness=-1 To test the method beyond the designs it was built on, we wrote nine further families \emph{after} the
method was frozen. \divbench has seven part styles whose seams run along cylinders and around hubs: motor end
caps, heat sinks, radial coolers, wheels, bearing brackets, saddle clamps and X-frames. \impbench has centrifugal impellers with curved, backswept blades, some under a shroud
that hides them from most views. \ffbench has mixed-flow impellers whose blades are twisted free-form sheets with
B-spline root fillets. In \bench nearly every concave junction is filleted; in the new families a fifth to a third of the
parts are designed without fillets, so a fillet is not always right.

\paragraph{\abctw}
holds 79 real thin-walled parts from ABC~\cite{koch2019abc}, chosen by a geometric filter and visual screening, with fewer junctions, only 63\% of them filleted.

\begin{table}[t]
  \caption{\textbf{Test splits of the five \twj subsets}: junctions of the ground truth and how much of each seam the
  two scan settings cover (seen $\ge$80\%, partial 30--80\%, occluded $<$30\%).}
  \label{tab:data}
  \centering
  \footnotesize
  \setlength{\tabcolsep}{3.5pt}
  \begin{tabular}{@{}lrrrcc@{}}
    \toprule
    & & & & \multicolumn{2}{c}{seen / partial / occluded (\%)} \\
    \cmidrule(l){5-6}
    test split & parts & junctions & filleted & \mainscan & \sparsescan \\
    \midrule
    \bench & 112 & 4{,}303 & 100\% & 91 / 8 / 1 & 63 / 25 / 13 \\
    \divbench & 84 & 1{,}731 & 79\% & 89 / 11 / 0 & 59 / 32 / 9 \\
    \impbench & 24 & 441 & 66\% & 82 / 1 / 17 & 64 / 18 / 18 \\
    \ffbench & 24 & 248 & 83\% & 100 / 0 / 0 & 75 / 25 / 0 \\
    \abctw & 79 & 1{,}048 & 63\% & 69 / 16 / 16 & 62 / 17 / 21 \\
    \bottomrule
  \end{tabular}
\end{table}

\subsection{Partial scans}
\label{sec:scanner}

\begin{figure*}[t]
  \centering
  \resizebox{0.87\linewidth}{!}{\input{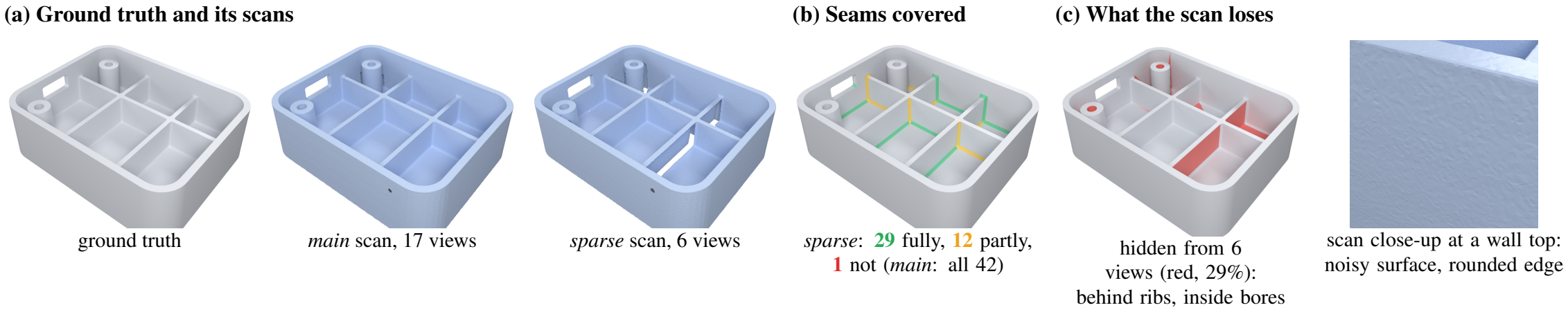}}
  \caption{\textbf{What the scanner sees.} (a) A test housing and its two scans. (b) Junctions of the ground truth
  coloured by the share of their seam the \sparsescan scan covers. (c) What a scan loses: six views leave the surface
  behind ribs and inside bores unseen (red), the face on the turntable is never measured, and the measured surface is
  noisy, with sharp edges rounded.}
  \label{fig:scanner}
\end{figure*}

\looseness=-1 Each part is scanned by a virtual structured-light scanner with exact ray casting (\cref{fig:scanner}). The part
rests on a turntable, which hides its lowest face. A point is measured only if both the camera and the projector,
$20^\circ$ apart, see it at less than $75^\circ$ from the surface normal, which reproduces the shadows real scanners
cast into concave corners. Depth noise grows at grazing angles, each view carries a small registration error, and
reflective dropouts punch holes. The fused cloud is meshed by screened Poisson
reconstruction~\cite{kazhdan2013screened}, and unseen regions stay open. The \textbf{main} setting has 17 views (8 turntable stops at two elevations and a top view). The
\textbf{sparse} setting has 6 views and no top view, leaving far more junctions partly or fully hidden
(\cref{tab:data}).

\subsection{Junction metrics}
\label{sec:metrics}

Each junction of the ground truth is tested against the predicted mesh in three ways:
\begin{itemize}[leftmargin=*,nosep]
  \item \textbf{Disconnected}: of the probes placed just inside the ground-truth material along the seam, three
  quarters must lie inside the prediction; a rib that stops short of a wall fails.
  \item \textbf{Missing fillet}: along a filleted seam, the predicted surface normals must turn gradually, as on a
  fillet, rather than abruptly, as at a sharp corner: the normal error must stay below half of what a sharp corner
  leaves. A uniform offset of the wall does not count.
  \item \textbf{Local deviation}: the point-to-surface error near the seam must not stand out: the test fails when
  it exceeds both twice the error away from all junctions and a quarter of the wall thickness, as when a step or boss
  beside the junction is missing.
\end{itemize}
\looseness=-1 A junction is in error if any test fails, and we count \emph{junction errors} per episode. A missing fillet counts
only if its radius is at least 1 unit, since the scans cannot tell a smaller one from a sharp corner
(\cref{sec:sections}). Junction errors only matter for a model with
the right overall shape. We call a prediction \emph{structurally correct} if it is a valid solid within 2 units (1\%)
of the ground truth in both directions at the 95th percentile, and compare junction errors only between such
predictions. A model is \emph{correct}, for short, if it is structurally correct and has no junction error (no more is
checked). We also report the
global metrics of CADENA~\cite{kabisov2026cadena}.

\subsection{Do the metrics measure junctions?}
\label{sec:metricval}

\paragraph{Controlled edits.}
We edited the ground-truth programs of the test parts one design element at a time. Removing
\emph{every} junction fillet leaves the median IoU at 0.996, keeps all 111 edited parts above an IoU of 0.95 and
moves the Chamfer distance from 0.257 to 0.259, within its sampling noise; the junction metric flags 94 parts. Of the
72 parts that still pass the IoU threshold with their ribs shortened by 20\%, it flags 64. Conversely, it stays
silent on dimensional edits that global metrics catch, such as a uniform offset (0 parts) or walls 20\% thicker (3).
It counts missing transitions only: not their kind or size, nor a fillet added where the design is sharp.

\paragraph{Blind human checks.}
One author, blind to the metric's verdict and the configuration, confirmed 8 of 9 disconnections, 12 of 20 local
deviations and, in sections at the fillet's scale, 27 of 30 missing fillets; 3 of 50 junctions scored as correct
had a problem (\cref{sec:supp-bench}).

\section{Experiments}
\label{sec:exp}

\begin{table}[t]
  \caption{\textbf{Existing methods, the base agent and ours on the test split.} Share (\%) of inputs for which a
  method returns the right structure (\emph{struct.}) and a \emph{correct} model (right structure, no junction
  error): 224 scans of \bench, 158 of \abctw, and the 191 clean meshes of the same parts. Agents: first run.}
  \label{tab:baselines}
  \centering
  \footnotesize
  \setlength{\tabcolsep}{2.1pt}
  \begin{tabular}{@{}lcccccc@{}}
    \toprule
    & \multicolumn{2}{c}{\bench scans} & \multicolumn{2}{c}{\abctw scans} & \multicolumn{2}{c}{clean meshes} \\
    \cmidrule(lr){2-3}\cmidrule(lr){4-5}\cmidrule(l){6-7}
    method & struct. & correct & struct. & correct & struct. & correct \\
    \midrule
    CADFit~\cite{nehme2026cadfit} & 0.0 & 0.0 & 5.1 & 0.6 & 44.0 & 12.0 \\
    cadrille-RL~\cite{kolodiazhnyi2026cadrille} & 1.8 & 0.0 & 1.3 & 0.0 & 6.8 & 0.0 \\
    CADENA-RL~\cite{kabisov2026cadena} & 8.5 & 1.3 & 20.3 & 1.3 & 34.0 & 5.2 \\
    \base & 100 & 76.8 & 91.1 & 66.5 & 100 & 95.8 \\
    \ours & 100 & \textbf{85.3} & 91.8 & 65.8 & 100 & \textbf{99.5} \\
    \bottomrule
  \end{tabular}
\end{table}

\begin{table*}[t]
  \caption{\textbf{\ours reduces junction errors, on the test split and on new parts.} Pairs of episodes
  on the same part, scan and seed, both structurally correct; Ours is \ours. \emph{err.\ ep.}: episodes with a
  junction error; \emph{errors}: junction errors in total. (a) The two registered comparisons. (b) Tests on parts generated, or families written, after the method was frozen, both scans and seeds pooled
  (registered analyses: footnotes). Intervals resample pairs in (a), whole parts in (b).}
  \label{tab:main}\label{tab:results}
  \centering
  \footnotesize
  \setlength{\tabcolsep}{2.4pt}
  \begin{minipage}[t]{0.49\linewidth}
    \centering
    \begin{tabular}[t]{@{}llccc@{}}
      \toprule
      \multicolumn{5}{@{}l}{(a) Test split of \bench (112 parts, 224 pairs per row)} \\
      comparison & scan & err.\ ep. & errors & $\Delta$/episode [95\% CI] \\
      \midrule
      \multirow{2}{*}{Base $\to$ Ours} & \mainscan & 52 $\to$ \textbf{26} & 275 $\to$ \textbf{63} & \ci{\mathbf{-0.95}}{-1.63}{-0.42} \\
      & \sparsescan & 59 $\to$ \textbf{35} & 340 $\to$ \textbf{154} & \ci{\mathbf{-0.83}}{-1.38}{-0.26} \\
      \midrule
      \multirow{2}{*}{+Probes $\to$ Ours} & \mainscan & 59 $\to$ \textbf{26} & 242 $\to$ \textbf{63} & \ci{\mathbf{-0.80}}{-1.19}{-0.45} \\
      & \sparsescan & 57 $\to$ \textbf{35} & 421 $\to$ \textbf{154} & \ci{\mathbf{-1.19}}{-1.96}{-0.48} \\
      \bottomrule
    \end{tabular}
  \end{minipage}\hfill
  \begin{minipage}[t]{0.495\linewidth}
    \centering
    \begin{tabular}[t]{@{}lrccc@{}}
      \toprule
      \multicolumn{5}{@{}l}{(b) Base $\to$ Ours on parts and families new to the method} \\
      subset & pairs & err.\ ep. & errors & $\Delta$/episode [95\% CI] \\
      \midrule
      \bench, new parts\smash{$^\ddagger$} & 383 & 87 $\to$ \textbf{45} & 532 $\to$ \textbf{178} & \ci{\mathbf{-0.92}}{-1.45}{-0.51} \\
      \midrule
      \divbench\smash{$^\S$} & 315 & 76 $\to$ \textbf{48} & 708 $\to$ \textbf{271} & \ci{\mathbf{-1.39}}{-2.21}{-0.65} \\
      \impbench & 96 & 22 $\to$ \textbf{12} & 193 $\to$ \textbf{81} & \ci{\mathbf{-1.17}}{-2.32}{-0.25} \\
      \ffbench\smash{$^\dagger$} & 47 & 10 $\to$ \textbf{0} & 86 $\to$ \textbf{0} & \ci{\mathbf{-1.83}}{-3.42}{-0.58} \\
      \bottomrule
    \end{tabular}
  \end{minipage}\\[2mm]
  \begin{minipage}{\linewidth}\scriptsize
    $^\ddagger$Without the episodes of one API endpoint whose results were far worse for every configuration;
    with them, as registered, \ci{-2.01}{-2.93}{-1.21}. $^\S$Registered on the first of its two runs:
    \ci{-1.32}{-2.21}{-0.44}. $^\dagger$\sparsescan scan; registered pooled with a low-cost scan setting
    (\cref{sec:limits}): \ci{-1.47}{-2.93}{-0.51}.
  \end{minipage}\par\vspace{1.5pt}
\end{table*}

\begin{figure*}[t]
  \centering
  \resizebox{\linewidth}{!}{\input{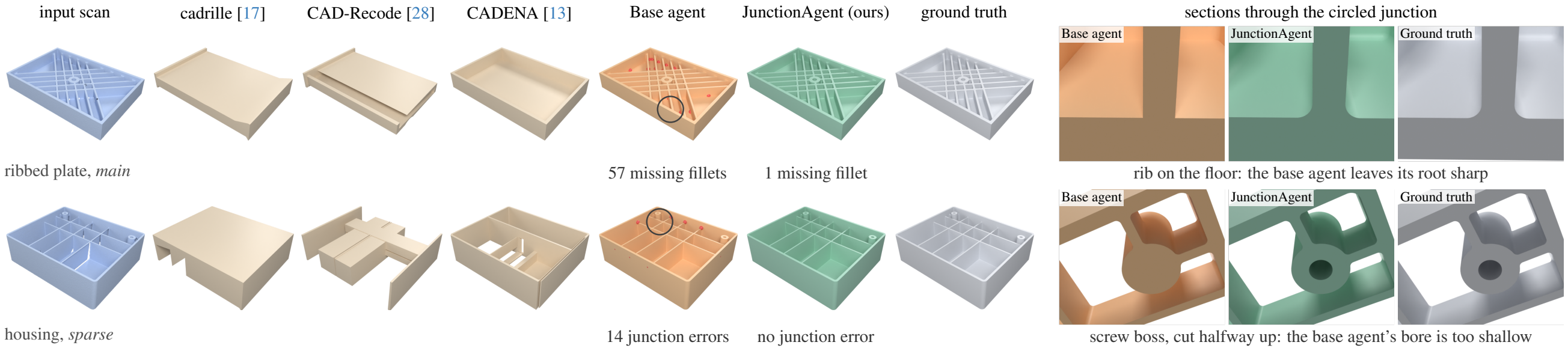}}
  \caption{\textbf{Results on test scans.} Learned reconstruction methods, run as published, rarely recover the
  structure of a partially scanned thin-walled part (\cref{tab:baselines}); the base agent does, but leaves junction
  errors (dots; red: missing fillet, violet: local deviation), which \ours avoids. Right: the three models cut
  through the circled junction. CADFit returns no program for six scans in ten; CAD-Recode, the predecessor of
  cadrille, is shown in its place.}
  \label{fig:qual}
\end{figure*}

\subsection{Protocol}
\label{sec:protocol}

\looseness=-1 On the test splits of \bench and \abctw we ran \base, \probes and \ours twice on the \mainscan and \sparsescan scans
of every part (2{,}292 episodes; the \emph{seeds} 0 and 1 number independent runs). Before these runs we froze the
tool, instructions, metrics and analysis code and registered two hypotheses: on \bench, \ours makes fewer junction
errors than \base, and fewer than \probes, under each scan; later tests were registered likewise
(\cref{tab:supp-registered} lists every registered test with its result, also those that failed; items numbered S
and sections with letters are in the supplement). A \emph{pair} is
two episodes on the same part, scan and seed that differ only in the configuration, counted when both models are
structurally correct (on \bench, every pair). We report the episodes with any junction error, the junction errors
in total, and the mean per-episode difference with a 95\% bootstrap interval~\cite{efron1993bootstrap}, significant
when it excludes zero. A multiple-test correction, resampling parts, other thresholds of the metric and re-running
the 21 episodes cut short by the API change no conclusion.

\subsection{Comparison with existing methods}
\label{sec:others}

\Cref{tab:baselines} compares complete systems by the share of test inputs for which they return a correct model
(\cref{sec:metrics}). Learned reconstruction methods, run as published, return a valid solid for 62--90\% of the
scans, the right structure for at most a fifth, and a correct model for at most 1.3\% (\cref{fig:qual}); even on the
complete meshes of our parts they are correct for at most 5\%. CADFit, which searches programs by optimization
without learning, is correct for 12\% of the complete meshes but, on scans that must first be closed for it, for one of 382
(\cref{sec:supp-results}). The base agent recovers the structure of every \bench
scan, but one in four of its models has junction errors: this is the gap we address. \ours raises the share of
correct models on \bench from 77\% to 85\% (75\% to 86\% over both runs) and leaves it unchanged on the real parts
of \abctw, where four in five junction errors are local shape deviations such as a missing step, which junction
evidence does not target (\cref{sec:supp-general}). On clean DeepCAD and Fusion360 meshes, the learned methods' own domain, both agents
also reach a higher IoU.

\subsection{Junction errors}
\label{sec:main}

\paragraph{\ours halves the episodes with junction errors.}
Both hypotheses hold (\cref{tab:main}a). With \ours, the episodes that have a junction error fall from 52 to 26 of
224 under the \mainscan scan and from 59 to 35 under the \sparsescan scan, and the junction errors from 615 to 217 in
total (1.37 to 0.48 per episode); 75 of the 448 pairs improve and 23 get worse. A metric that does not use the
junction graph agrees: missed blend faces fall from 4.8\% to 1.8\%. The generic probes alone
bring no detectable change (615 to 663). Run time is similar (median 14.1 vs.\ 14.9 minutes per episode; 13\% more
input tokens).
The error rate falls by 71--76\% where walls, floors and ribs meet and by 45\% at bosses
(\cref{fig:supp-jtypes}); most of the gain is in missing fillets (431 to 107), but local deviations and
disconnections decrease as well.

\paragraph{Partial observation is the cause, and global metrics do not see it.}
On the complete ground-truth meshes of the same parts, \base has junction errors in 8 of 112 episodes, against 25 and
27 on their two scans: the agent can build these junctions; on a scan it does not check them.
Under the CADENA protocol the three configurations are indistinguishable on the test scans (median Chamfer distance
0.24$\times10^{-3}$ for all, mean IoU 93.2--94.0), although their junction errors differ almost threefold.

\subsection{New parts and new families}
\label{sec:general}\label{sec:robust}

The test split shares its generator with the development parts, so we repeated the comparison on parts the method
had never met, each time registered in advance (\cref{tab:main}b). On a second held-out split of 111 newly generated
\bench parts, \ours removes 0.92 junction errors per episode, as on the test split (0.89). On the seven part styles
of \divbench the reduction is 1.39, and negative in every family; on impellers with curved blades (\impbench) it is
1.17, with missing blade-root fillets falling from 91 to 7. On twisted free-form blades (\ffbench), \base leaves
blade roots sharp in 10 of 47 episodes, typically all roots of a part at once (\cref{fig:teaser}, bottom row), and
\ours in none; of the learned methods' 144 predictions on impellers, one is structurally correct.
On development parts \ours also makes fewer junction errors under each of six variants of the scanner
(\cref{fig:robust}).

\subsection{What removes the errors}
\label{sec:ablation}

\begin{table}[t]
  \caption{\textbf{A review without evidence removes the errors too, at a price.} Two series of registered tests,
  each paired with its own \base; the two series did not run side by side. Left: the review instruction with a list
  of the candidate's junctions, without our tool. Right: \ours in the tests of \cref{tab:main}. Change (\%) of
  junction errors and of mean run time; share (\%) of the junctions of parts designed without fillets that the
  model fillets (\base $\to$ method; any radius; not counted by the junction metric; 3, 8, 21, 7 and 5 such parts).}
  \label{tab:mech}
  \centering
  \footnotesize
  \setlength{\tabcolsep}{2.4pt}
  \begin{tabular}{@{}lcccccc@{}}
    \toprule
    & \multicolumn{3}{c}{review without evidence} & \multicolumn{3}{c}{\ours} \\
    \cmidrule(lr){2-4}\cmidrule(l){5-7}
    test set & errors & time & sharp filleted & errors & time & sharp filleted \\
    \midrule
    \bench & $-69$ & $+24$ & 38 $\to$ 77 & $-65$ & $-2$ & 58 $\to$ 25 \\
    \bench, new & $-45$ & $+26$ & 60 $\to$ 94 & $-67$ & $-3$ & 70 $\to$ 67 \\
    \divbench & $-79$ & $+38$ & 27 $\to$ 83 & $-62$ & $+3$ & 35 $\to$ 18 \\
    \impbench & $-96$ & $+42$ & 30 $\to$ 95 & $-58$ & $+3$ & 43 $\to$ 25 \\
    \ffbench & $-100$ & $+26$ & 3 $\to$ 99 & $-100$ & $+32$ & 23 $\to$ 43 \\
    \midrule
    pooled & & & 34 $\to$ 90 & & & 45 $\to$ 33 \\
    \bottomrule
  \end{tabular}
\end{table}

\ours adds two things to the generic probes, which alone bring no detectable gain on \bench or, in a registered
test, on \divbench (\ci{+0.11}{-0.34}{+0.54} and \ci{-0.88}{-1.86}{+0.03} errors per episode): the instruction
to review junctions and the tool that does the review. Two further registered tests separate them
(\cref{sec:supp-mech}).

\paragraph{The review removes the errors.}
Given the same instruction, word for word, but not our tool, the agent checks its junctions itself: it still has the scan and the planar
sections of \probes, but no verdict per junction. A second control also gives it a list of its model's junctions.
Run side by side with \ours on \bench, neither differs detectably from it in junction errors: the hypotheses we had
registered, that the tool removes more, are not supported (\ci{-0.06}{-0.20}{+0.07} and \ci{+0.05}{-0.03}{+0.13}
per episode). We then ran the second control as a method of its own, side by side with \base on the five test sets
of \cref{tab:main}. As registered, it makes fewer junction errors than \base on each (45--100\%), like \ours
(\cref{tab:mech}). The agent thus has the skill and the tools to get junctions right; what it lacks is a pointer to
where its feedback is blind.

\paragraph{The evidence makes the review faster and more restrained.}
Side by side with the two controls, an episode of \ours takes about a quarter less time (\bench: 26\% and 21\%,
\ci{-3.3}{-3.9}{-2.8} and \ci{-2.5}{-3.0}{-2.1} minutes; \divbench: 24\% and 23\%) and 27--31\% fewer input
tokens. It also fillets less by default: on the \divbench parts designed without fillets, \ours fillets 14\% of
the junctions and the controls 84\% and 86\% (\cref{fig:supp-sharpsec}), with radii of 0.5--0.7 units, which the
junction metric does not count. That is the radius at which these scans render a truly sharp corner (0.55--0.71
units): an agent that cuts its own sections sees a rounded corner and has no measure of the
scan's blur, which the tool takes from the candidate's convex edges. \Cref{tab:mech} shows the same pattern on
every test set, in separate runs: the review with the list takes 24--42\% longer than its \base and fillets nine in
ten such junctions; \ours takes as long as its \base on four of five sets (\ffbench: 32\% longer) and fillets one
in three. The price is paid at the scan's limit, where \ours leaves more small fillets sharp (172 against 62 and 60
junction errors on \divbench; \cref{sec:limits}). Removing the visibility states or the images of the report, or
adding a submission gate or a parameter-refinement step, shows no detectable gain, and a tool that schedules fillets
for the kernel adds errors on new parts (\cref{tab:ablation}).

\subsection{Edges outside junctions}
\label{sec:edges}

\begin{figure}[t]
  \centering
  \scriptsize
  \setlength{\tabcolsep}{0.7pt}
  \renewcommand{\arraystretch}{0.6}
  \newcommand{\rtile}[2]{\raisebox{-0.5\height}{\includegraphics[width=#1\linewidth]{figures/realsec/#2.png}}}
  \begin{tabular}{@{}cccc@{}}
    design & design, section & \base & with edge evidence \\[3pt]
    \rtile{0.222}{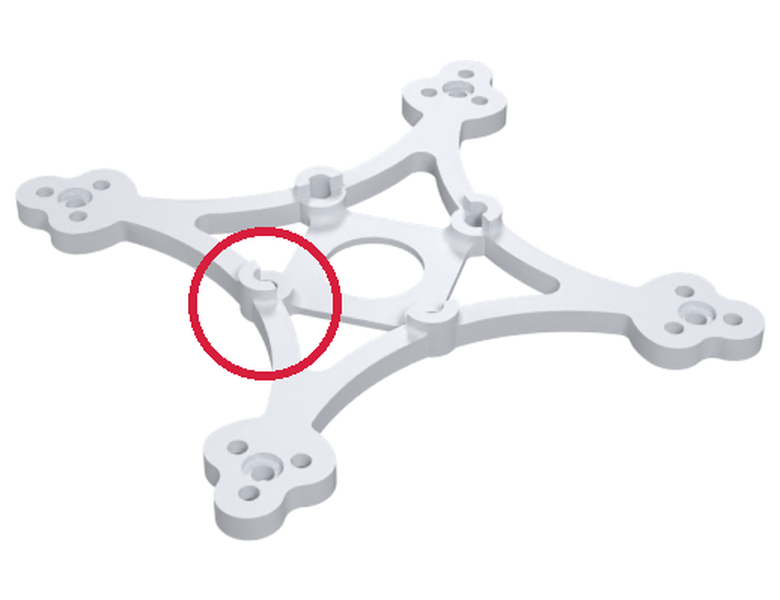} & \rtile{0.253}{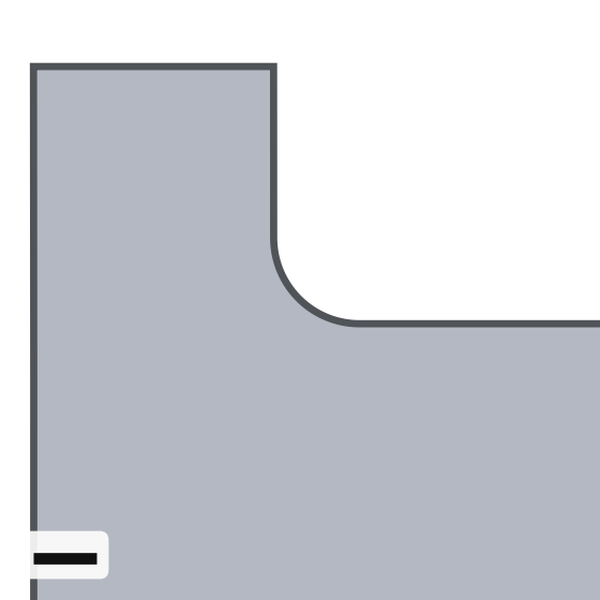} & \rtile{0.253}{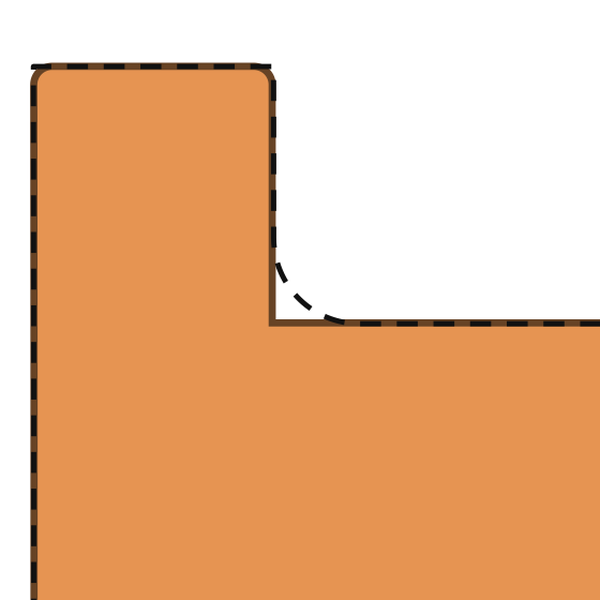} & \rtile{0.253}{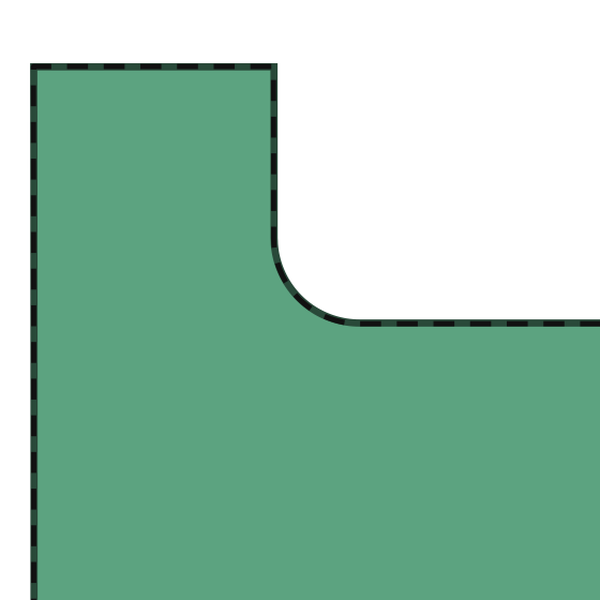} \\
    \addlinespace[4pt]
    \rtile{0.222}{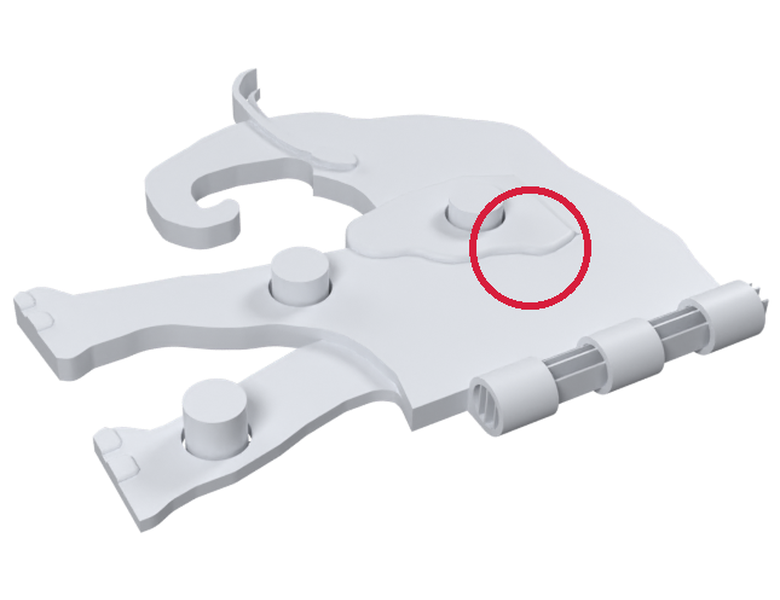} & \rtile{0.253}{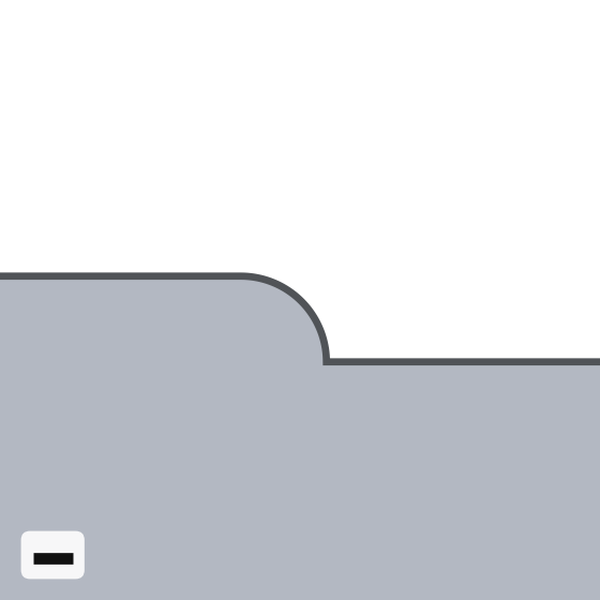} & \rtile{0.253}{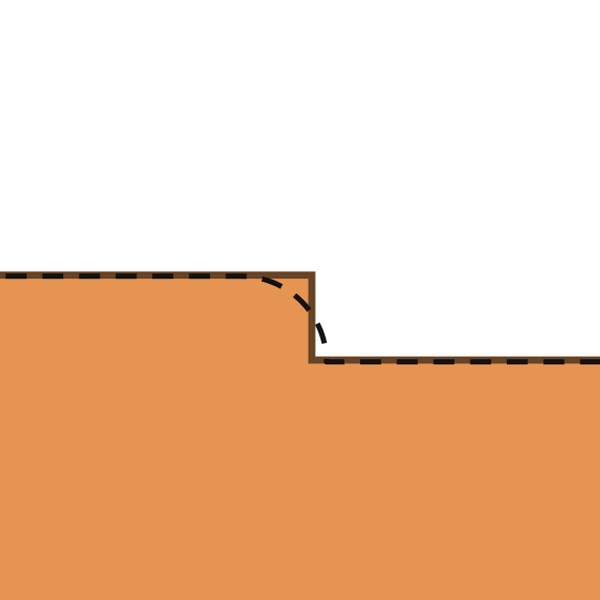} & \rtile{0.253}{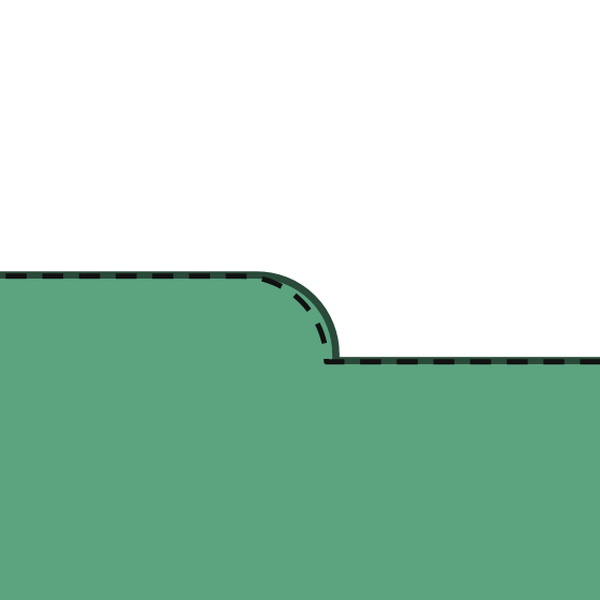}
  \end{tabular}
  \caption{\textbf{Blends recovered on real parts.} Two blend faces that \base misses and \oursedge recovers by the
  registered test, confirmed by human reviewers of the blind check. Sections across the blend at the circled place
  (dashed: design; bar: 1 unit). More cases: \cref{fig:supp-realsec}.}
  \label{fig:realsec}
\end{figure}

Half of the blends of real parts are rounds on outer edges, which the tool ignores and can take for scanner blur.
\oursedge checks every other edge in the same way, against a scanner calibration
(\cref{sec:supp-edges}); we froze it and registered two hypotheses before testing. On \roundbench, 72 new \bench parts with rounds of 1--3.5 units on outer edges, \base misses 22 of 444 rounds,
\ours 82 and \oursedge none (\ci{-0.15}{-0.31}{-0.03} per episode), with as few junction errors as \ours (35 vs.\
33). On simulated scans of 96 new real thin-walled ABC parts, chosen by a fixed rule for their small blends, it
leaves out 19\% fewer blend faces than \base (966 to 782, \ci{-1.06}{-2.01}{-0.25}); two further runs, registered as
a replication, confirm it (2{,}258 to 1{,}767, \ci{-1.40}{-2.61}{-0.41}), also when a blend counts only if 90\% of it
matches. Two authors checked 110 sampled cases blind: none of the faces counted as recovered is a chamfer, and about
two thirds of the sampled differences between the two agents are real, in either direction
(\cref{fig:realsec}). No change in blends added at sharp edges or in junction errors is detectable, and
\ours alone shows no gain there (\ci{+0.52}{-0.92}{+2.25}).

\section{Limitations and failure cases}
\label{sec:limits}\label{sec:remaining}

\paragraph{Evidence stops where the scan does.}
The tool reports only what the scan resolves, and the agent stops checking where it raises no issue. On \divbench,
fillets of 1.0--1.2 units, at the limit of the scan, are then left sharp, where an agent that reviews its junctions
on its own fillets them, as it fillets nearly every junction (\cref{sec:ablation}): 172 against 62 junction errors
in 159 episodes (\ci{+0.70}{+0.07}{+1.68}). Below that limit the evidence does not decide either: on parts designed
without fillets, \ours still puts fillets of about half a unit at a third of the junctions, as \base does
(\cref{tab:mech}). A coarser scan raises the limit: a simulated low-cost handheld scanner rounds every sharp corner
to $r\approx2$, the tool then raises false issues even on the ground truth, and the gain on \bench is no longer
significant (\ci{-0.56}{-1.57}{+0.46}). And what no view reaches stays open: at bosses, 102 of the 117 errors \ours
leaves are blind bores drilled too shallow or through, whose bottoms no scan reaches; they recur across runs and do
not yield to more views.

\paragraph{What tool and metric do not read.}
The tool does not measure strongly oblique corners (where backswept blades meet a hub, errors fall only from 89 to
72), nor check the B-spline fillets an agent builds on twisted blades, and its edge evidence knows rounds but not
chamfers, which it reads as rounds that the agent then builds. The junction metric does not count a fillet that is
added where the design is sharp, of the wrong size or replaced by a chamfer; added fillets of one unit or more and
wrong radii are rare with the two regular scans, but under the low-cost scan \ours fillets nearly every junction of
all-sharp parts. Tool and metric share one junction extractor, and \divbench leaves out transitions it does not
recognise.

Future work should extend the evidence to the transitions it cannot yet read (chamfers, oblique and free-form
junctions), add priors on design intent for what the scan does not decide (fillets at its resolution limit, the
bottoms of blind bores), and take the method to real scanners and other agents.

\section{Conclusion}
\label{sec:conclusion}

A frontier coding agent recovers the shape of thin-walled parts from partial scans but gets junctions wrong in ways
global metrics do not see. Reviewing the model junction by junction removes most of these errors, also on nine
families written after the method was frozen, and junction evidence lets the agent do so in about a quarter less time than
a review of its own and with far fewer fillets added by default. \twj and its junction metrics make such errors
measurable where global metrics stay silent. For
this agent, what was missing at junctions was neither modelling skill nor measurement tools, but a pointer to where
its feedback is blind.

\clearpage
\section*{LLM Usage Statement}
The method studied in this paper is itself an LLM agent (Codex CLI with \texttt{gpt-6-astra}), and every reported
episode was produced by it. An LLM assistant also made the first selection of the real parts from renderings, which
an author reviewed, and the demonstration on generated meshes uses a text-to-image model (\texttt{gpt-image-2}).
Beyond that, LLM coding assistants (Claude Code and Codex CLI) were used throughout the project under the authors'
direction. They wrote most of the code (part generators, virtual scanner, junction-graph extractor, junction tool,
metrics, evaluation harness, analysis and figure scripts), ran the experiments and the statistical analyses,
contributed to the design of the method and of the experiments, searched related work, and drafted and edited the
text, tables and figures of this paper, and LLMs (Codex and Gemini) gave feedback on drafts.
The authors chose the problem, directed and decided the method, the benchmark and every registered test, carried
out the blind human checks themselves, checked the results and the text, and take full responsibility for all
content.

\clearpage
\renewcommand{\theHsection}{supp.\arabic{section}}
\maketitlesupplementary
\renewcommand{\thesection}{\Alph{section}}
\setcounter{section}{0}
\renewcommand{\thefigure}{S\arabic{figure}}\setcounter{figure}{0}
\renewcommand{\thetable}{S\arabic{table}}\setcounter{table}{0}
\renewcommand{\theequation}{S\arabic{equation}}\setcounter{equation}{0}
\makeatletter
\renewcommand{\theHfigure}{S\arabic{figure}}\renewcommand{\theHtable}{S\arabic{table}}\renewcommand{\theHequation}{S\arabic{equation}}
\makeatother

\noindent\textbf{Overview.} The sections follow the paper: \cref{sec:supp-method} gives the details of the method
(\cref{sec:method}) and \cref{sec:supp-bench} those of the benchmark and its metric (\cref{sec:bench}).
\Cref{sec:supp-protocol} describes the protocol and lists every test we registered with its result, including those
that did not come out as hypothesized (\cref{tab:supp-registered}). \Cref{sec:supp-results} has the settings of the
other methods and further results on the test split, \cref{sec:supp-general} the new families, real parts and the
tests that did not support the method, \cref{sec:supp-mech} the two control tests behind \cref{sec:ablation}, and
\cref{sec:supp-edges} the edge evidence with its checks on real parts. Analyses made after a test are marked post
hoc.

\section{Method details (Sec.~\ref{sec:method})}
\label{sec:supp-method}

\paragraph{Episodes.}
Each episode runs the Codex CLI non-interactively (\texttt{codex exec}) with \texttt{gpt-6-astra} at reasoning effort
\emph{xhigh} as a disposable operating-system user with its own configuration directory. Web search, sub-agents,
image generation and other built-in features are disabled; the only tools are those of our MCP server
(\cref{tab:tools}). The working directory contains the scan (\texttt{target.stl}), the instructions and nothing else;
part identifiers, ground truth and evaluation data are readable only by the evaluator. Budgets: 40 minutes plus 5
minutes to submit, 20 calls to \texttt{score}, 200 to \texttt{run\_program}, 12 to \tool. After the runs we audited all
2{,}673 episodes of the main test and its development validation: every episode received only its own instructions,
and none accessed the network.

\begin{table}[b]
  \centering
  \footnotesize
  \setlength{\tabcolsep}{3pt}
  \begin{tabular}{@{}llccc@{}}
    \toprule
    tool & returns & Base & +Probes & Ours \\
    \midrule
    inspect, render & scan summary, renders & \checkmark & \checkmark & \checkmark \\
    run\_program & validity, kernel diagnosis & \checkmark & \checkmark & \checkmark \\
    score ($\le$20) & CD, F-score, overlays & \checkmark & \checkmark & \checkmark \\
    section, thickness & scan cuts, wall thickness & & \checkmark & \checkmark \\
    junctions ($\le$12) & per-junction verdicts & & & \checkmark \\
    \bottomrule
  \end{tabular}
  \caption{\textbf{Tools per configuration.} All configurations share the agent, the task description and the
  budgets. \ours and the two control configurations of \cref{sec:supp-mech}, which have the tools of +Probes, add the
  instruction to review junctions.}
  \label{tab:tools}
\end{table}

\paragraph{Instructions.}
The complete instructions of \ours, as one test episode received them, follow. \base and \probes receive the same
text without the tools they lack and without the text on junctions.
{\lstset{basicstyle=\ttfamily\fontsize{5.6}{6.4}\selectfont}
\begin{lstlisting}
# Task: reconstruct a mechanical part as an editable CAD program

`target.stl` in this directory is a triangle mesh of a mechanical part. It is already normalised: centred on its bounding-box centre, with its largest extent equal to 200 units.

## Deliverable
- `model.py`: a CadQuery program (cadquery 2.8 on OCP 7.9) that assigns the final solid to a variable named `result`, in the same coordinate frame as `target.stl` (do not rescale or re-centre afterwards).
- Model it the way a CAD engineer would: named parameters at the top (dimensions, wall thicknesses, radii, counts, spacings), then features (sketch + extrude/revolve, shell, cuts, holes, fillets, patterns). Do not approximate the shape with many tiny pieces. The result must be one valid solid.
- Finish by calling the `submit` tool with the path of your program. The episode ends after `submit`.

## Environment
- MCP server `cad` provides the tools listed below.
- `python` in this directory has cadquery, trimesh and numpy if you want to analyse `target.stl` yourself.
- Work only inside this directory. Do not search the file system or the internet for this part, its source or any dataset, and do not download anything.

## Tools
- `inspect_target`: summary numbers and a render of the target.
- `run_program(path)`: execute your program; validity report, errors (a failed fillet lists the faulty contours with coordinates), render of your solid.
- `score(path)`: compare your solid with the target: voxel IoU, chamfer distance, F-score, bounding-box deltas, an overlay render and missing/extra-material renders. At most 20 calls; calls on programs that fail to execute are not counted.
- `render(which, views, path)`: extra views of the target or of your solid.
- `section(axis, at)`: cut the target with the plane {axis = at}: section loops with shape tags (circle / rectangle / polygon with dimensions) and a plot.
- `thickness(n_samples)`: ray-cast wall thickness of the target: dominant thickness values with their area share, and the thinnest spots.
- `junctions(path)`: junction report for your solid (at most 12 calls). It splits your solid into sheets (walls, floors, ribs, bosses) and the junctions where they meet, and checks each junction against the target in cross-sections across its seam: whether the target shows that corner, the fillet radius it shows there, wall offsets and local misfit. It also lists target regions your solid does not explain and near-miss gaps between sheets.
- `submit(path, note)`: submit the final program.

## Protocol
Iterate: write `model.py`, run it, score it, improve it. Aim for a faithful and editable model. Global scores barely react to errors at junctions (a missing fillet, a rib that stops short of a wall, a wrong local thickness), so once the overall shape is right, call `junctions` and work through its report: fix the junctions marked `issue` (a `note` is weaker evidence: look at the section images before acting on it), check near-miss gaps and unexplained regions, and decide `unseen` and `unresolved` junctions (the target shows nothing there, or nothing the scan can resolve) from the design intent of the rest of the part. Wall-clock limit: 40 minutes; submit your best program before the limit or when the score budget is used up.

## About this input
This mesh comes from a simulated 3D scan: the surface is noisy, it has holes, and whole regions (for example the underside) may be missing. Reconstruct the intended part, not the scan artifacts.
\end{lstlisting}}

\paragraph{Junction graph and sections.}
All lengths are in \emph{units} of 1/200 of the part's largest extent. Faces are paired across a small thickness by
inward ray casting; a group of paired faces is a sheet. A blend is an unpaired small-radius face that joins two faces
tangentially. Connections of the same pair of sheets are split into spatial clusters, each a junction with its seam
points, the thicknesses $t_a,t_b$ of its sheets ($t=\min(t_a,t_b)$), its kind (sharp, filleted, or mixed when only
part of the seam is filleted) and its blend radius $r$. Each junction has $k=5$ stations along its seam, chosen in
farthest-point order. The section plane is orthogonal to the seam, and the section is evaluated within a half-width
$W=\max(4t,3r)$. Stations whose opening angle lies outside $[25^\circ,155^\circ]$ are skipped, and no radius is
estimated beyond $120^\circ$. A station is seen when the scan's section crosses the corner bisector near the apex.

\paragraph{Blur and verdict rules.}
\Cref{eq:radius} applied at the candidate's sharp convex edges gives the scan's blur. With its 25th percentile $b$
(default 0.5), a radius below $\tau=\max(1.6\,b,\;b+0.3)$ is treated as indistinguishable from a sharp corner
(\cref{fig:supp-sections}). A junction is an \st{issue} if the scan shows a fillet ($r_\text{scan}>\tau$) where the
candidate is sharp, or one more than twice the candidate's radius; if every seen station (at least two) shows less
than $0.6$ of a candidate fillet larger than $\tau$; if the walls are offset by more than $\max(t/4,\,0.3)$; if the
95th percentile of scan-to-candidate distances within $2t$ of the seam exceeds $\max(2p_{95},\,t/4,\,0.3)$, where
$p_{95}$ is the same statistic over the whole scan; or if part of the seam is sharp while the rest is filleted.
Differences in radius alone become notes rather than issues. A junction is \st{ok} when it is seen at $\ge$60\% of
its stations with none of these, \st{partial} when seen at fewer, and \st{unseen} when no station is seen. The
report also flags unexplained scan regions (connected clusters of scan samples farther than
$\max(0.6,\,3\times\text{median})$ from the candidate, with area, extent and whether they lie inside or outside it)
and near-miss gaps (pairs of sheets that come within $0.6\,t$ of each other without forming a junction).

\begin{figure*}[t]
  \centering
  \input{figures/scanner_sections_fig}
  \caption{\textbf{One rib--floor junction, cut across its seam}: ground truth (black) and \mainscan scan (blue), for
  the part with its fillets removed, scaled down and as designed, with the radius the junction tool measures; and a
  junction the \sparsescan scan does not see.}
  \label{fig:supp-sections}
\end{figure*}

\paragraph{Edge evidence (\oursedge).}
\label{sec:supp-edgetool}
Real parts carry many of their blends away from junctions, on which the junction tool reports nothing.
\oursedge adds evidence on these edges; its junction rules, report format and agent are those of \ours, and its
instructions add one sentence that announces the new part of the report. The extractor also lists the edges that
belong to no junction: sharp convex and concave edges at least 1.5\% of the part's diagonal long and not adjacent to
a blend, and the blend faces (cylinders and tori) outside junctions. At three stations per edge the tool cuts
candidate and scan orthogonally to the edge and reads the radius with \cref{eq:radius}; because the faces beside an
outer edge are often narrow, the wall fits and the radius search are restricted to the straight part of each face.
Edges are grouped by convexity, by the candidate's state (sharp or blended) and by direction, and at most 12 edges
per group are measured.

\begin{figure*}[t]
  \centering
  \begin{minipage}[b]{0.56\linewidth}
    \includegraphics[width=\linewidth]{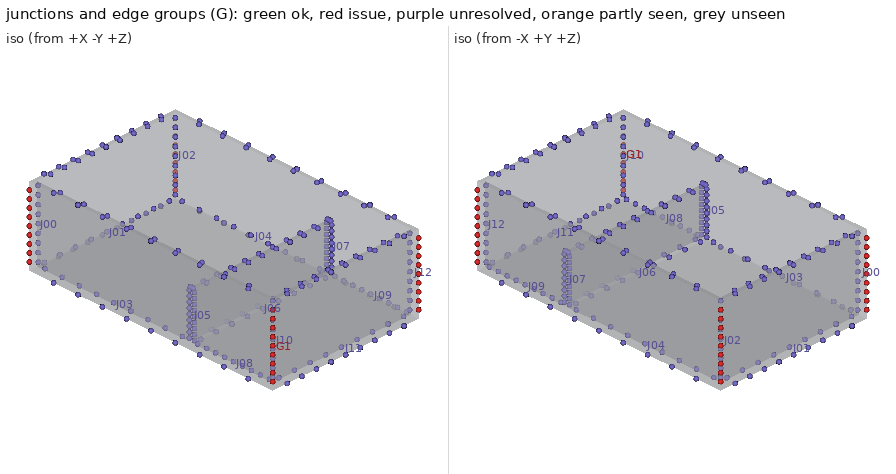}
  \end{minipage}\hspace{0.03\linewidth}
  \begin{minipage}[b]{0.25\linewidth}
    \includegraphics[width=\linewidth]{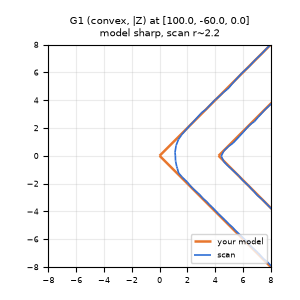}
  \end{minipage}
  \caption{\textbf{Edge evidence as the agent receives it} (a demonstration part). Left: the overview image marks
  junctions (J) and edge groups (G) by status; the four vertical outer edges (G1, red) are sharp in the candidate but
  rounded in the scan. Right: the section plot of that group, candidate in orange and scan in blue. The report's line
  for this group states that the scan shows rounds of $r\approx2.2$ at all four edges and that the candidate's edges
  are sharp.}
  \label{fig:supp-edges}
\end{figure*}

Readings are interpreted with a calibration measured once per scanner setting, on 18 \roundbench calibration designs
with their sharp copies and 54 further calibration parts, none of which was used in an agent run. Sharp convex edges read 0.57 units in the median (95th percentile 0.86) under the
\mainscan scan and 0.64 (0.94) under the \sparsescan scan; rounds of 1.25 units read 1.27 and 1.35. A group of sharp
candidate edges is an \st{issue} when at least two of its edges, and at least a quarter of those seen, read above the
range of sharp edges (1.08 and 1.10), or when fewer edges read clearly round (above 1.65) at two stations. Its other
seen edges are \st{unresolved}, never \st{ok}, since a round below the scan's resolution reads like a sharp edge. A
group of candidate rounds is an \st{issue} only when the scan reads every seen edge as sharp while the candidate's
radius is one the scanner clearly resolves, or when it reads a radius more than twice as large. The report lists the
groups with the scan's radius estimate, the edges seen and checked and a reason, marks \st{issue} groups in the
overview image and adds a section plot for each (\cref{fig:supp-edges}). When the blur read at the candidate's sharp
convex edges exceeds the calibrated range (0.90 and 0.97 units), the tool uses the scanner's typical value instead:
where a candidate has sharp edges in place of the design's rounds, the junction tool alone reads those rounds as
scanner blur and then treats small scan radii as sharp (\cref{sec:supp-edges}).

\section{Benchmark and metric (Sec.~\ref{sec:bench})}
\label{sec:supp-bench}

\paragraph{\bench.}
\emph{Housings} are shelled boxes with rounded corners, internal ribs in one or two directions and, from level~3,
screw bosses and gussets; level~4 adds draft, curved corner walls and side openings. \emph{Ribbed plates} carry rib
grids, from level~3 diagonal or radial-and-ring rib patterns around a central boss, and a perimeter lip.
\emph{Brackets} are L- and channel-shaped with gussets and holes. Dimensions, wall and rib thicknesses, rib layouts
and fillet radii are sampled per part; in half of the parts all groups of junctions share one radius, in the others
the groups differ. All concave junction edges are filleted, which makes a missing fillet an unambiguous error. The
test split has 18, 34, 34 and 26 parts at levels 1 to 4.

\begin{figure*}[t]
  \centering
  \input{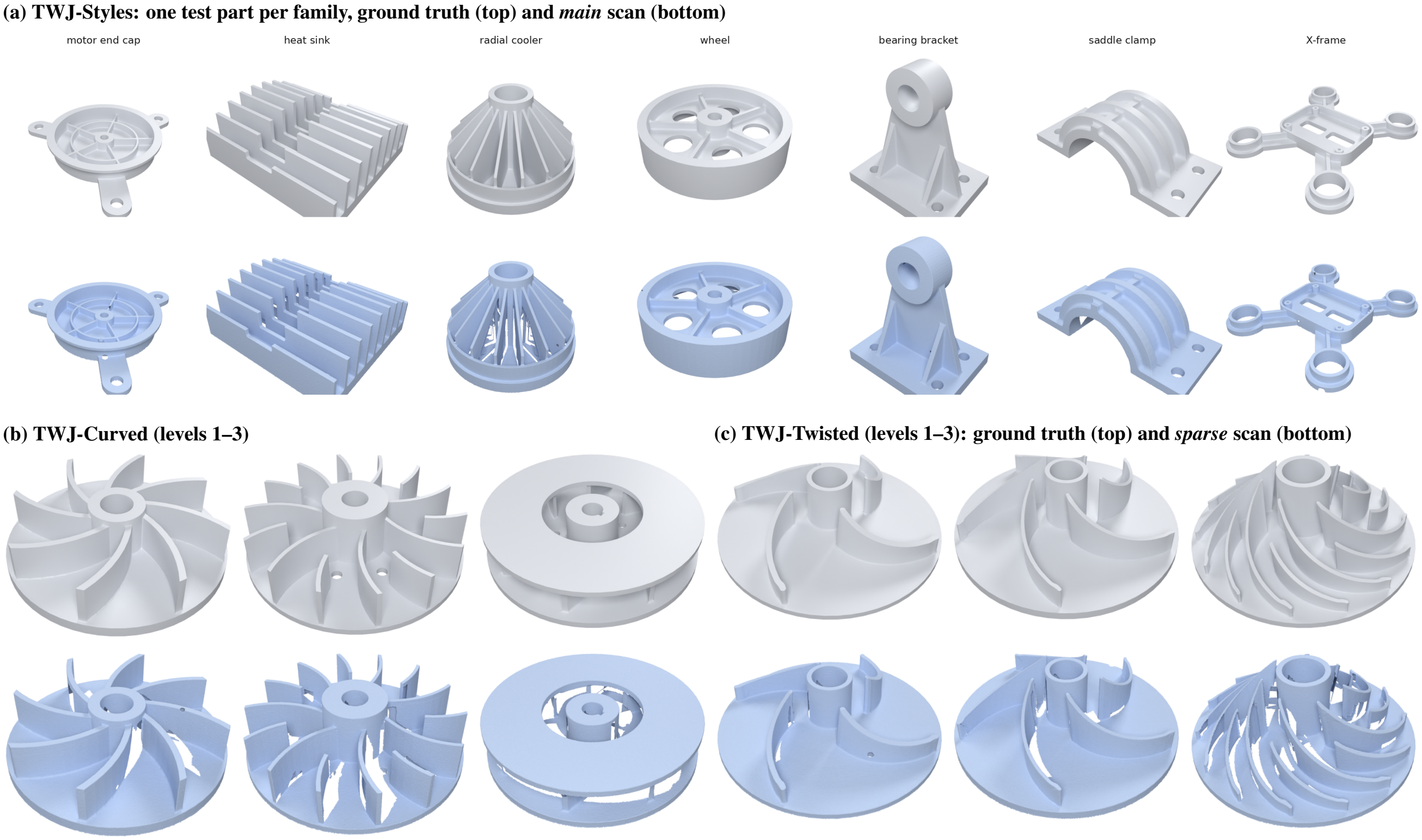}
  \caption{\textbf{Part families written after the method was frozen}, with the scans the agents receive.}
  \label{fig:supp-gallery}
\end{figure*}

\paragraph{Families written after the method was frozen.}
Each is a parameterised CadQuery program whose levels add features (\cref{fig:supp-gallery}). \divbench has seven
families, 28 test parts per level: motor end caps (a cup with a hub and radial ribs; ring rib and bosses; ears, flange and
cable notch), heat sinks (extruded fins; falling fin heights and flanges; a cross-cut), radial coolers (a core tube
with radial fins; sloped fin tops; an outer ring), wheels (hub and rim joined by a web; holes or spokes; ribs and a
keyway), bearing brackets (a web tapering towards a horizontal boss; gussets and holes), saddle clamps (a half-ring
with bolt ears; arch ribs; a crown rib) and X-frames (a plate with four arms ending in motor rings; lip and
standoffs; cut-outs). Fillet radii are sampled per junction group: a fifth of the parts are sharp, 40\% use one
radius everywhere, the rest differ by group. Every fillet is a cylinder or a torus, which the junction-graph
extractor recognises; we left out designs whose blends it does not (a tube meeting a tube, spherical or drafted
round shells).
\impbench has centrifugal impellers: a back disk, a hub with a bore and backswept blades, each
the wall between two concentric vertical cylinders, so that a blade meets the disk along a planar arc with a torus
fillet and the hub along a vertical line with a cylinder fillet; level~2 adds splitter blades and balance holes,
level~3 a shroud on the blade tops. Seven of its 24 test parts are sharp.
\ffbench has mixed-flow impellers: a hub of revolution with a thin-walled nose tube and blades
lofted through horizontal sections that wrap 35--75$^\circ$ around the axis and lean by up to $35^\circ$; the kernel
fillets their roots with B-spline surfaces. To build the ground truth of this set, the extractor gained a switch,
off by default and off in the tool, that accepts a B-spline face as a blend. Five of its 24 test parts are sharp.
\roundbench adds rounds of 1--3.5 units to the outer edges of the three \bench families (each group independently
sharp with probability 0.35; 72 test parts with 222 convex rounds among 7{,}180 blend faces). Development and test
parts come from separate seeds; all parts of \divbench, \impbench and \ffbench built as valid solids.

\paragraph{Real parts.}
\label{sec:supp-abcsel}
\abctw is a set of thin-walled parts from ABC~\cite{koch2019abc}. From 1{,}929 candidates, a geometric filter (one
valid solid, 20--1{,}500 faces, at least three junctions, median wall thickness at most 4\% of the part's size, at
least half of the surface thin-walled) kept 617. From renderings, an AI assistant made an initial selection against
written criteria, which an author then reviewed: walls, ribs, bosses or lips that stand on a floor or plate and form
junctions; no purely planar parts, solid blocks, wireframes, free-form parts or near-duplicates from the same
document. Each split was selected before any agent was run on its parts: 79 test, 20 development and 63 held-out
parts. The 96 \emph{real thin-walled parts} of \cref{sec:edges} were selected later by a fixed rule on the ground
truth alone: of the 617 candidates, 450 had not been used and come from other documents than every used part; 136 of
them have at least six blend faces of 1--4 units, at most 150 blend faces and at most 800 faces; one per document or
shape leaves 127, which a fixed random order splits into 16 development and 96 test parts (4{,}157 blend faces,
1{,}787 of them convex). No part was chosen or removed by eye.

\paragraph{Scanner.}
\label{sec:supp-scan}
\Cref{tab:supp-scan} lists the settings. Surface farther than two sample spacings from any measurement is cut away
after meshing. The \lowscan setting imitates an entry-level handheld scanner (\cref{sec:supp-lowq}).

\begin{table}[t]
  \centering
  \footnotesize
  \setlength{\tabcolsep}{2.5pt}
  \begin{tabular}{@{}lll@{}}
    \toprule
    (for a 100\,mm part) & \mainscan / \sparsescan & \lowscan \\
    \midrule
    turntable stops & 8 / 3 & 4 \\
    elevations & $20^\circ$, $50^\circ$, top / $10^\circ$, $45^\circ$ & $15^\circ$, $45^\circ$ \\
    baseline, grazing limit & $20^\circ$, $75^\circ$ & same \\
    point spacing & 0.2\,mm & 0.6\,mm \\
    depth noise $\sigma$ & 0.03\,mm & 0.15\,mm \\
    registration error & 0.02\,mm, $0.01^\circ$ & 0.15\,mm, $0.08^\circ$ \\
    reflective dropouts & 3, radius 1--2\,mm & 10, 2--4.5\,mm \\
    Poisson depth & 9 & 8 \\
    \bottomrule
  \end{tabular}
  \caption{\textbf{Virtual scanner settings.} Depth noise is $\sigma$ at normal incidence and grows with the
  incidence angle $\theta$ as $\sigma\,(1+2(1-\cos\theta))$; meshes are screened-Poisson reconstructions trimmed beyond two point spacings.}
  \label{tab:supp-scan}
\end{table}

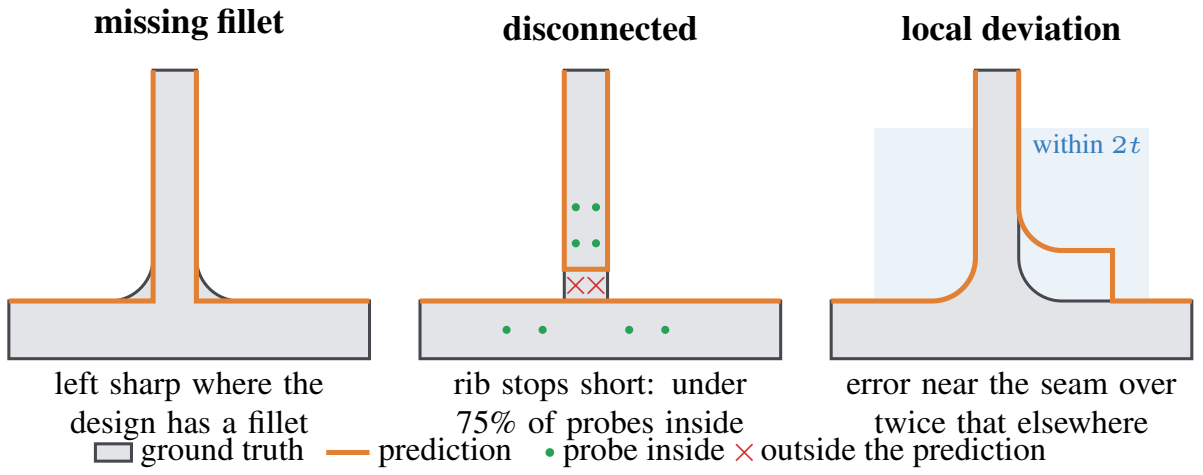
\begin{figure}[t]
  \centering
  \resizebox{\linewidth}{!}{\definecolor{gtfill}{RGB}{226,228,232}\definecolor{gtline}{RGB}{70,72,78}\definecolor{predline}{RGB}{226,128,52}
\definecolor{okgreen}{RGB}{40,160,85}\definecolor{errred}{RGB}{214,40,40}
\begin{tikzpicture}[x=1cm, y=1cm, font=\fontsize{6.5}{7.6}\selectfont,
    gt/.style={draw=gtline, line width=0.6pt, fill=gtfill},
    pred/.style={draw=predline, line width=1.0pt},
    lab/.style={align=center, inner sep=1pt, anchor=north, text width=2.7cm, execute at begin node=\hyphenpenalty 10000\relax},
    head/.style={inner sep=0pt, anchor=south, font=\fontsize{7}{8}\selectfont\bfseries}]
  \begin{scope}[shift={(0,0)}]
    \node[head] at (1.25,2.2) {missing fillet};
    \path[gt] (0,0) -- (2.5,0) -- (2.5,0.4) -- (1.6,0.4) arc[start angle=270, end angle=180, radius=0.3] -- (1.3,2.0)
      -- (1.0,2.0) -- (1.0,0.7) arc[start angle=0, end angle=-90, radius=0.3] -- (0,0.4) -- cycle;
    \draw[pred] (0,0.4) -- (1.0,0.4) -- (1.0,2.0);
    \draw[pred] (2.5,0.4) -- (1.3,0.4) -- (1.3,2.0);
    \node[lab] at (1.25,-0.05) {left sharp where the design has a fillet};
  \end{scope}
  \begin{scope}[shift={(2.85,0)}]
    \node[head] at (1.25,2.2) {disconnected};
    \path[gt] (0,0) -- (2.5,0) -- (2.5,0.4) -- (1.3,0.4) -- (1.3,2.0) -- (1.0,2.0) -- (1.0,0.4) -- (0,0.4) -- cycle;
    \draw[pred] (0,0.4) -- (2.5,0.4);
    \draw[pred] (1.0,2.0) -- (1.0,0.62) -- (1.3,0.62) -- (1.3,2.0);
    \foreach \x in {1.08,1.22} { \node[errred, font=\fontsize{6}{6}\selectfont, inner sep=0pt] at (\x,0.51) {$\times$}; }
    \foreach \y in {0.8,1.05} { \foreach \x in {1.08,1.22} { \fill[okgreen] (\x,\y) circle (0.028); } }
    \foreach \x in {0.6,0.85,1.45,1.7} { \fill[okgreen] (\x,0.2) circle (0.028); }
    \node[lab] at (1.25,-0.05) {rib stops short: under 75\% of probes inside};
  \end{scope}
  \begin{scope}[shift={(5.7,0)}]
    \node[head] at (1.25,2.2) {local deviation};
    \fill[cvprblue!10] (0.3,0) rectangle (2.2,1.6);
    \node[anchor=north east, inner sep=1pt, font=\fontsize{5.5}{5.5}\selectfont, text=cvprblue] at (2.2,1.6) {within $2t$};
    \path[gt] (0,0) -- (2.5,0) -- (2.5,0.4) -- (1.6,0.4) arc[start angle=270, end angle=180, radius=0.3] -- (1.3,2.0)
      -- (1.0,2.0) -- (1.0,0.7) arc[start angle=0, end angle=-90, radius=0.3] -- (0,0.4) -- cycle;
    \draw[pred] (0,0.4) -- (0.7,0.4) arc[start angle=270, end angle=360, radius=0.3] -- (1.0,2.0);
    \draw[pred] (2.5,0.4) -- (1.95,0.4) -- (1.95,0.75) -- (1.6,0.75) arc[start angle=270, end angle=180, radius=0.3] -- (1.3,2.0);
    \node[lab] at (1.25,-0.05) {error near the seam over twice that elsewhere};
  \end{scope}
  \draw[gtline, line width=0.6pt, fill=gtfill] (0.6,-0.71) rectangle ++(0.25,0.12);
  \node[anchor=west, inner sep=1pt] at (0.87,-0.65) {ground truth};
  \draw[pred] (2.2,-0.65) -- ++(0.3,0);
  \node[anchor=west, inner sep=1pt] at (2.52,-0.65) {prediction};
  \fill[okgreen] (3.75,-0.65) circle (0.03); \node[anchor=west, inner sep=1pt] at (3.8,-0.65) {probe inside};
  \node[errred, inner sep=0pt] at (5.1,-0.65) {$\times$}; \node[anchor=west, inner sep=1pt] at (5.17,-0.65) {outside the prediction};
\end{tikzpicture}}
  \caption{\textbf{The three junction tests}, sketched on the cross-section of a rib standing on a floor. A
  ground-truth junction is in error if the prediction leaves it sharp where it is filleted, if the rib does not reach
  the floor, or if the prediction deviates near the seam much more than elsewhere, \eg a missing step or boss.}
  \label{fig:metrics}
\end{figure}

\paragraph{Metric thresholds.}
Each ground-truth junction carries its seam points, probe directions into the material, thickness $t$ and
radius $r$ (\cref{fig:metrics}). Connectivity probes sit $0.35\,t$ inside the ground-truth material; a junction is
connected if $\ge$75\% of its probes lie inside the prediction. The fillet test uses seam points where a sharp corner
would tilt the normal by $\ge15^\circ$. At each, the angle between the ground-truth normal and the best-matching
normal of the prediction within $r+t/4$ is divided by the angle a sharp corner would leave there; $\rho$ is the
median of this ratio over the seam (about 0 for a reproduced fillet, about 1 for a sharp corner), and the fillet
counts as recovered when $\rho<0.5$. Local deviation compares the 95th percentile error within $2t$ of the seams
with the error beyond $3t$, floored at 0.5, and requires more than twice that and more than $t/4$. The junction
errors of the main text leave out missing fillets with $r<1$ (0.5\% of the part's extent), which the scans cannot
tell from sharp corners; \emph{all junctions} counts them too. A junction that fails several tests is one junction
error; breakdowns by kind count it as disconnected first, else as missing a fillet, else as a local deviation.
Structural correctness: a valid solid with point-to-surface 95th percentiles $\le2$ in both directions.

\begin{figure}[t]
  \centering
  \includegraphics[width=0.9\linewidth]{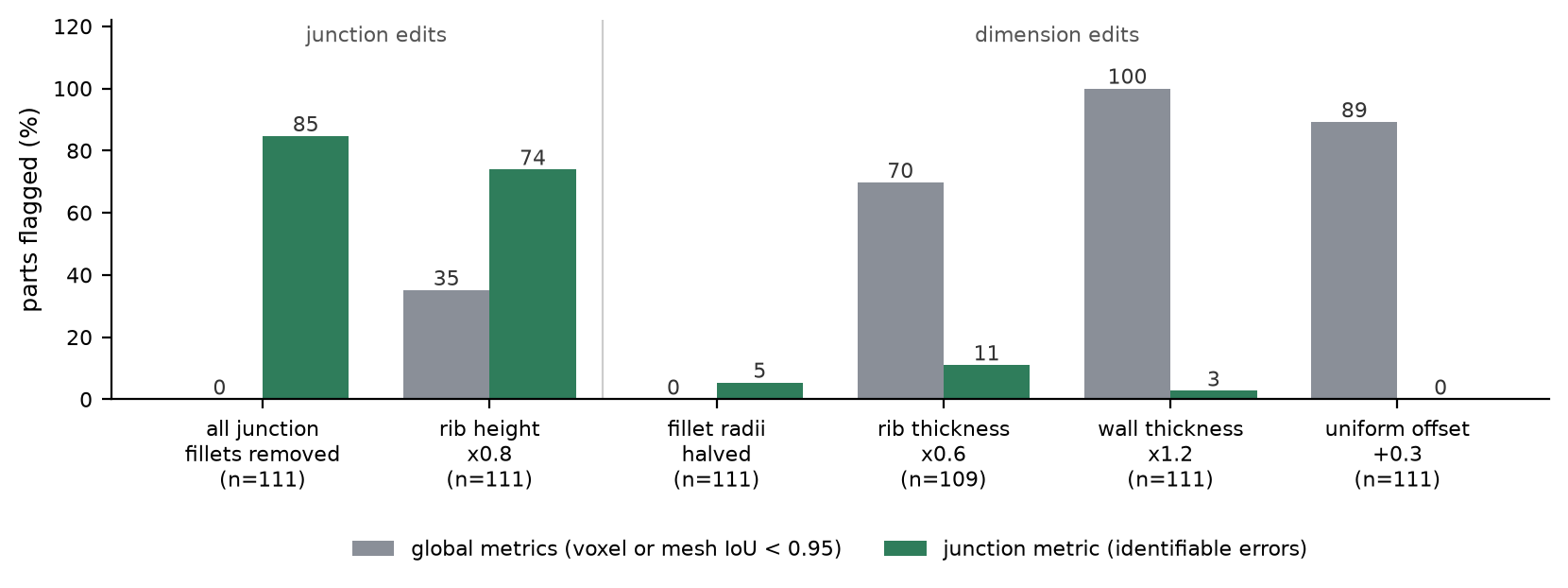}
  \caption{\textbf{Global metrics miss junction errors.} Share of 111 test parts flagged after editing one design
  element of the ground-truth program (the uniform offset is 0.3 units). Grey: voxel or mesh IoU below 0.95. Green:
  junction errors.}
  \label{fig:controls}
\end{figure}

\paragraph{Controlled edits and blind human checks.}
\label{sec:supp-human}
\Cref{fig:controls} shows the controlled edits of \cref{sec:metricval}: removing every junction fillet makes the
junction metric flag 94 of the 111 edited parts, and 108 when fillets below one unit are counted too.
One author labelled junctions of test predictions blind to the metric's verdict and the configuration; the agreement
below is between annotator and metric. In views of the whole part with the junction marked (109 junctions), the
annotator saw a problem at 8 of 9 junctions reported as disconnected and at 12 of 20 reported as local deviations,
mostly a missing feature next to the junction, but at only 5 of 30 reported as missing a fillet, and at 3 of 50
scored as correct: missing fillets of 0.3--1 units cannot be seen at this scale. A second study, fixed in writing
before the labelling, showed the same 30 junctions and 20 controls (junctions of the same episodes whose fillet the
metric found) in sections zoomed to the fillet's scale. The annotator judged 27 of the 30 as sharp and 17 of the 20
controls as filleted like the ground truth (3 as clearly smaller); Cohen's $\kappa\approx0.83$. This confirms that
the fillets the metric reports are absent from the predicted B-rep. It is not an independent estimate of the
metric's error rate: the sections were placed with the metric's own scores, and the highlighted blend faces come
from the extractor the metric uses.

\paragraph{Thresholds and sampling (post hoc).}
\label{sec:supp-thresholds}
We recomputed the comparisons of \cref{tab:main} from the saved per-junction measurements with each of the metric's
five thresholds varied alone; at the registered values the recomputation reproduces the reported counts exactly. The
radius cut-off matters most, as it decides which fillets enter (\cref{tab:supp-thresholds}). On the \bench test split
the difference is significant for every cut-off from none (1{,}328 to 440 errors, \ci{-1.98}{-3.09}{-1.01}) to 2
units, and so it is on the new parts and on \divbench; the relative reduction falls from 65\% at one unit to 45--49\%
at 1.5--2 units, since the fillets \base misses are mostly small. Blade-root fillets of the impellers are nearly all
below 1.5 units: the difference there is significant up to 1.25 units on \impbench and 1.5 units on \ffbench. The
other four thresholds, varied by 13--25\% in either direction, change the difference on the \bench test split by at
most 0.03 errors per episode and leave every comparison of \cref{tab:main} significant. Re-extracting the
ground-truth junction graphs with two other sampling seeds changes the junction count of a third of the parts but
not the result: \ours removes 64\% and 65\% of \base's junction errors, against 65\% with the graphs used throughout.

\begin{table*}[t]
  \centering
  \footnotesize
  \setlength{\tabcolsep}{3.2pt}
  \begin{tabular}{@{}lccccc@{}}
    \toprule
    & \multicolumn{5}{c}{a missing fillet counts from a radius of (units)} \\
    \cmidrule(l){2-6}
    comparison & 0.75 & 1 (registered) & 1.25 & 1.5 & 2 \\
    \midrule
    \multirow{2}{*}{\bench test} & 984 $\to$ 359 & 615 $\to$ 217 & 409 $\to$ 180 & 301 $\to$ 166 & 247 $\to$ 125 \\
    & \ci{-1.40}{-2.14}{-0.71} & \ci{-0.89}{-1.38}{-0.46} & \ci{-0.51}{-0.88}{-0.18} & \ci{-0.30}{-0.55}{-0.04} & \ci{-0.27}{-0.45}{-0.13} \\
    \multirow{2}{*}{\quad \probes $\to$ \ours} & 855 $\to$ 359 & 663 $\to$ 217 & 401 $\to$ 180 & 300 $\to$ 166 & 242 $\to$ 125 \\
    & \ci{-1.11}{-1.93}{-0.40} & \ci{-1.00}{-1.60}{-0.46} & \ci{-0.49}{-0.88}{-0.15} & \ci{-0.30}{-0.56}{-0.03} & \ci{-0.26}{-0.46}{-0.09} \\
    \multirow{2}{*}{\bench, new parts} & 660 $\to$ 207 & 532 $\to$ 178 & 434 $\to$ 177 & 405 $\to$ 177 & 375 $\to$ 170 \\
    & \ci{-1.18}{-1.76}{-0.68} & \ci{-0.92}{-1.41}{-0.50} & \ci{-0.67}{-0.98}{-0.40} & \ci{-0.59}{-0.89}{-0.34} & \ci{-0.54}{-0.82}{-0.30} \\
    \multirow{2}{*}{\divbench} & 928 $\to$ 351 & 708 $\to$ 271 & 472 $\to$ 132 & 366 $\to$ 119 & 167 $\to$ 101 \\
    & \ci{-1.83}{-2.79}{-0.91} & \ci{-1.39}{-2.21}{-0.65} & \ci{-1.08}{-1.80}{-0.47} & \ci{-0.78}{-1.37}{-0.30} & \ci{-0.21}{-0.35}{-0.09} \\
    \multirow{2}{*}{\impbench} & 362 $\to$ 141 & 193 $\to$ 81 & 164 $\to$ 81 & 149 $\to$ 75 & 19 $\to$ 9 \\
    & \ci{-2.30}{-3.81}{-1.04} & \ci{-1.17}{-2.29}{-0.27} & \ci{-0.86}{-1.93}{-0.06} & \ci{-0.77}{-1.84}{+0.01} & \ci{-0.10}{-0.29}{+0.01} \\
    \multirow{2}{*}{\ffbench} & 98 $\to$ 0 & 86 $\to$ 0 & 33 $\to$ 0 & 13 $\to$ 0 & 0 $\to$ 0 \\
    & \ci{-2.08}{-3.66}{-0.81} & \ci{-1.83}{-3.38}{-0.62} & \ci{-0.70}{-1.49}{-0.13} & \ci{-0.28}{-0.61}{-0.02} & --- \\
    \bottomrule
  \end{tabular}
  \caption{\textbf{The results under other radius cut-offs} (post hoc). Junction errors over the pairs of
  \cref{tab:main} and the mean difference per episode (95\% interval, resampling parts) when a missing fillet counts
  from another radius than the registered one unit; \base $\to$ \ours unless stated.}
  \label{tab:supp-thresholds}
\end{table*}

\paragraph{A metric without the junction graph.}
\label{sec:supp-blendmetric}
The junction metric and the tool use the same extractor to split a solid into sheets and junctions. As a check that
does not depend on it, we score every blend face of the ground-truth B-rep with a rolling radius of at least one
unit, fillets and rounds alike, wherever it lies (8{,}205 faces on the 112 test parts of \bench). A face counts as
missing when the median angle between the normals at 60 samples of the face and the best-matching normals of the
model within $1.25\,r+0.003\,D$ ($D$: diagonal of the part's bounding box) is at least $12^\circ$: a sharp edge in
place of a blend gives $22.5^\circ$, a blend of a different radius a few degrees. On the test split \base misses
4.8\% of the blend faces and \ours 1.8\% (1{,}563 and 577 of 32{,}820; \ci{-2.20}{-3.96}{-0.99} per episode,
resampling parts), a reduction of 63\% next to the 65\% of the junction metric.

\paragraph{What the two fillet tests do not see.}
\label{sec:supp-blindspots}
Both the fillet test of the junction metric and the blend-face test ask whether the surface turns gradually where
the design has a blend. Neither checks the kind of transition or its size. To measure this we edited the
ground-truth programs of the test parts once more and scored the edited solids as if they were predictions
(\cref{tab:supp-blendcontrols}). With every fillet removed, the junction metric flags every filleted junction. With
every fillet replaced by a flat chamfer of the same setback, it flags only a quarter of them, and the blend-face
test fewer than half of the faces: a chamfer has one intermediate normal, which is enough for both tests. With every
radius halved or doubled, neither test reacts. A stricter form of the blend-face test, which counts a face as missed
unless 90\% of its samples (instead of half) find a normal within $12^\circ$, flags 93\% of the chamfers and still
ignores radii. The junction metric therefore counts missing transitions, not wrong ones. For the results on \bench
the difference is small, because the agents rarely chamfer (4, 4 and 2 of the 448 programs of \base, \probes and
\ours contain a chamfer); it matters for the real parts of \cref{sec:supp-edges}, where we report both readings.
Nor does the metric count a fillet that the model adds where the design is sharp, or a wrong radius. Read from the
submitted B-reps (post hoc), radii lie within a factor 1.5 of the design at 96.1\% and 98.7\% of the filleted
junctions of \base and \ours on \bench (94.4\% and 98.0\% on \divbench); counting radii off by more than a factor
of two and added fillets of at least one unit as errors gives 670 and 251 errors on \bench
(\ci{-0.94}{-1.44}{-0.49}), against 615 and 217. Smaller fillets added at sharp junctions are read in
\cref{sec:supp-mech}.

\begin{table}[t]
  \centering
  \footnotesize
  \setlength{\tabcolsep}{3pt}
  \begin{tabular}{@{}lccc@{}}
    \toprule
    & junction & \multicolumn{2}{c}{blend-face test} \\
    \cmidrule(l){3-4}
    edit of the design & metric & registered & strict \\
    \midrule
    fillets removed & 100 & 92.6 & 95.3 \\
    fillets $\to$ chamfers & 24.5 & 44.1 & 92.5 \\
    radii halved & 0.0 & 0.2 & 1.7 \\
    radii doubled & 0.4 & 0.4 & 0.7 \\
    \bottomrule
  \end{tabular}
  \caption{\textbf{Edits the fillet tests see and do not see} (post hoc; 93 \bench test parts for which the kernel
  built every edit). Share (\%) of the 2{,}526 filleted junctions flagged as missing a fillet by the junction metric,
  and of the 7{,}288 blend faces flagged as missed by the blend-face test. \emph{Strict}: a face is missed unless
  90\% of its samples find a normal within $12^\circ$ (registered: half). \roundbench gives the same picture
  (chamfers: 21.4, 44.8 and 95.9).}
  \label{tab:supp-blendcontrols}
\end{table}

\section{Protocol and all registered tests (Sec.~\ref{sec:protocol})}
\label{sec:supp-protocol}

Hypotheses, metrics, scope and analysis code were fixed in writing before each split was run, and the tool,
instructions and evaluation were frozen under a version tag of our repository; the first test episode of each split
started after that tag. \Cref{tab:supp-registered} lists every test we registered on test data, in order, with its
result, including those that did not come out as hypothesized. The record is our own and was not deposited with a
third party, so it constrains us rather than proving the absence of later analyses; every analysis made after a
test is marked as post hoc where it is reported. Two rows of \cref{tab:main}b show more than was registered: the
\divbench row pools a second run that was added after the registered first one, and the \ffbench and held-out rows
are subsets of the registered analyses; the footnotes of that table and \cref{tab:supp-registered} give the
registered numbers.

\begin{table*}[t]
  \centering
  \footnotesize
  \setlength{\tabcolsep}{3pt}
  \begin{tabular}{@{}llp{5.9cm}p{4.9cm}l@{}}
    \toprule
    & data & hypothesis (registered before the runs) & result: mean paired difference [95\%] & outcome \\
    \midrule
    H1 & \bench test, each scan & \ours makes fewer junction errors than \base & \ci{-0.95}{-1.63}{-0.42}, \ci{-0.83}{-1.38}{-0.26} & holds \\
    H2 & \bench test, each scan & \ours makes fewer junction errors than \probes & \ci{-0.80}{-1.19}{-0.45}, \ci{-1.19}{-1.96}{-0.48} & holds \\
    --- & DeepCAD, Fusion360 & \ours is not worse than \base on clean standard meshes (mean IoU within 1 point) & IoU: \ci{+0.00}{-0.00}{+0.01}, \ci{-0.61}{-1.85}{+0.01} & yes, no \\
    --- & \bench, 111 new parts & H1 replicates & \ci{-2.01}{-2.83}{-1.23}; without one endpoint \ci{-0.92}{-1.35}{-0.54} & holds \\
    H3 & \bench, new parts & fillet scheduling reduces junction errors further & \ci{+0.48}{+0.10}{+0.87} & \textbf{more errors} \\
    H4 & \bench, new parts$^*$ & \st{ok} verdicts certify junctions better than a deviation check of equal coverage & errors among certified junctions 0.53\% [0.24, 0.88]; the check is as reliable & rejected \\
    H5 & \divbench, first run & H1 on seven new part styles & \ci{-1.32}{-2.21}{-0.44} & holds \\
    H6 & \impbench & H1 on curved-blade impellers & \ci{-1.17}{-2.32}{-0.25} & holds \\
    H7 & \bench test, \lowscan scan & H1 under a low-cost scanner & \ci{-0.56}{-1.57}{+0.46} & not supported \\
    H8 & \ffbench & H1 on twisted blades, \sparsescan and \lowscan scans & \ci{-1.47}{-2.93}{-0.51} & holds \\
    H9 & \bench, new parts, \lowscan & tool v0.4 makes fewer junction errors than \base & \ci{-0.11}{-1.70}{+1.31} & not supported \\
    H10 & \ffbench, new parts & v0.4 builds blade-root radii closer to the design than v0.3 & $|\ln(r_\text{built}/r_\text{design})|$: \ci{+0.04}{-0.03}{+0.12} & not supported \\
    --- & real solid parts & effect of \ours on complex-junction errors (two-sided) & \ci{+0.07}{-0.13}{+0.31} & no effect \\
    H11 & \roundbench test & \oursedge misses fewer rounds on outer edges than \base & missed rounds: \ci{-0.15}{-0.31}{-0.03} & holds \\
    H12 & real thin-walled parts & \oursedge misses fewer blend faces than \base & missed blend faces: \ci{-1.06}{-2.01}{-0.25} & holds \\
    H13 & real solid parts & as H12 (secondary) & \ci{-1.79}{-5.79}{+1.79} & not supported \\
    H12r & real thin-walled parts & H12 again, in two further runs & \ci{-1.40}{-2.61}{-0.41} & holds \\
    H14 & \bench test, new runs & \ours makes fewer junction errors than \probes with the review instruction & \ci{-0.06}{-0.20}{+0.07} & not supported \\
    H15 & \bench test, new runs & \ours makes fewer junction errors than review + list & \ci{+0.05}{-0.03}{+0.13} & not supported \\
    H16 & \bench, new parts & review + list makes fewer junction errors than \base & \ci{-0.58}{-1.03}{-0.11} & holds \\
    H17 & \impbench & as H16 & \ci{-2.08}{-3.55}{-0.88} & holds \\
    H18 & \ffbench, \sparsescan & as H16 & \ci{-2.85}{-4.81}{-1.08} & holds \\
    H19 & \bench test, new runs & as H16 & \ci{-0.90}{-1.50}{-0.41} & holds \\
    H20 & \divbench & as H16 & \ci{-1.93}{-3.15}{-0.94} & holds \\
    H21 & \divbench, new runs & \probes makes fewer junction errors than \base & \ci{-0.88}{-1.86}{+0.03} & not supported \\
    \bottomrule
  \end{tabular}
  \caption{\textbf{Every registered test and its result}, in the order of registration. H1 abbreviates ``\ours makes
  fewer junction errors than \base''. Results are junction errors per episode unless another measure is named.
  $^*$Evaluated offline on episodes already collected.}
  \label{tab:supp-registered}
\end{table*}

\paragraph{Statistics.}
A \emph{seed} numbers independent repeated runs of an agent on the same input; it is not passed to the model, whose
sampling we do not control. Pairs are formed on (part, scan, seed) with both predictions structurally correct;
shares of correct models are taken over all inputs. Intervals are percentile bootstraps with 4{,}000 resamples, over
pairs for H1--H3, H5, H7, H9 and the replication on new parts, and over whole parts for H6, H8 and every test from
H10 on, as registered. The two scans and two seeds
of a part are not independent, so we also resampled whole parts where pairs were registered: on the \bench test
split, \base to \ours becomes \ci{-0.95}{-1.69}{-0.39} (\mainscan) and \ci{-0.83}{-1.38}{-0.25} (\sparsescan),
\probes to \ours \ci{-0.80}{-1.22}{-0.44} and \ci{-1.19}{-2.24}{-0.33}, and pooled over both scans \base to \ours is
\ci{-0.89}{-1.37}{-0.45} (615 to 217 errors in 448 pairs). With a Holm correction over the four tests of H1 and H2,
all remain significant (largest adjusted one-sided bootstrap $p=0.003$). Comparing only structurally correct pairs
cannot favour \ours on \bench, where every prediction of every configuration is structurally correct.

\paragraph{Episodes cut short and API endpoints.}
\label{sec:supp-heldout}
Episodes cut short by the API (a turn that fails without a submission, or a timeout with requests slower than
40\,s on average; 21 of the 2{,}292 episodes of the main test, spread over all configurations) were re-run once. We
computed three scorings (re-run, dropped, as-run), which agree on every conclusion; later tests were scored the same
way.
All configurations of an input always ran on the same API endpoint, so every pair compares episodes from one
endpoint. An endpoint can serve a different model under the same model name, which we cannot verify. One endpoint of
the second held-out split returned far worse results for every configuration (2.8 to 7.9 more junction errors per
episode on the same parts). With it, as registered, \ours reduces junction errors by \ci{-2.01}{-2.83}{-1.23} per
episode; without it by \ci{-0.92}{-1.35}{-0.54}, which matches the test split and is the number \cref{tab:main}b
reports. That endpoint's episodes mostly end with a final message in a deviating format and use more reasoning
tokens; we screened every batch of this paper for this pattern, admitted further endpoints only after an anchor test
fixed in advance (one endpoint failed it and was not used), and found that leaving out every test pair with such an
ending changes nothing (\base to \ours \ci{-1.07}{-1.70}{-0.48} on the remaining 296 pairs, against
\ci{-0.89}{-1.38}{-0.46} on all 448).

\paragraph{Release.}
\label{sec:supp-release}
We will release the generators of all procedural part families with the seeds of every split, the generated parts
with their ground-truth programs, B-reps and junction graphs; for the ABC parts, their identifiers, the selection
rules and the scripts that rebuild scans and annotations; the virtual scanner, the scans and the calibration files;
the extractor, the metrics and the analysis scripts at the tagged versions the tests used; the agent harness with
the instructions of every configuration and every tool version; and, for every episode of the paper, the submitted
program and solid, the log of tool calls and the evaluation row, together with the registration records.

\section{Existing methods and the test split (Secs.~\ref{sec:others} and \ref{sec:main})}
\label{sec:supp-results}

\begin{figure*}[t]
  \centering
  {\scriptsize\newlength{\bw}\setlength{\bw}{0.72\linewidth}%
  \makebox[0.1428\bw][c]{input scan}\makebox[0.1428\bw][c]{cadrille}\makebox[0.1428\bw][c]{CAD-Recode}%
  \makebox[0.1428\bw][c]{CADENA}\makebox[0.1428\bw][c]{\base}\makebox[0.1428\bw][c]{\ours}%
  \makebox[0.1428\bw][c]{ground truth}}\\[1pt]
  \includegraphics[width=0.72\linewidth]{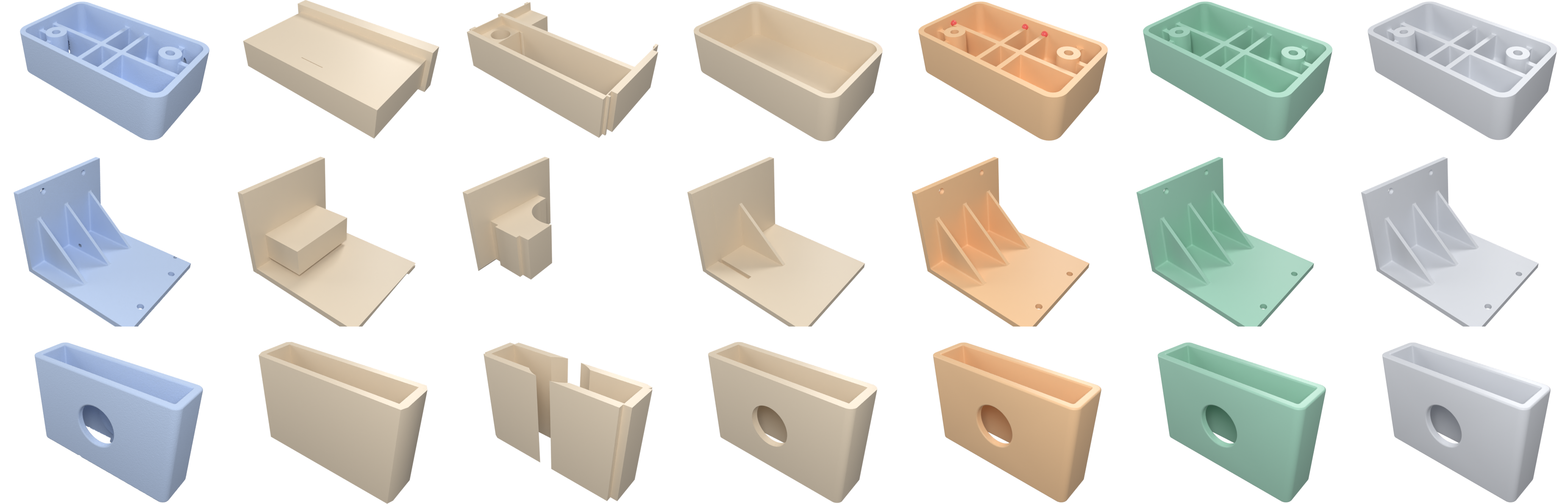}
  \caption{\textbf{Raw outputs on the same inputs} (\mainscan scan, seed 0), chosen to show a housing and a bracket
  of \bench and a real part of \abctw. The learned methods return the wrong structure on the first two; on the
  housing the base agent has eight junction errors (red dots) and \ours none.}
  \label{fig:baselines}
\end{figure*}

\paragraph{How the other methods were run.}
\label{sec:supp-baselines}
Every method receives the same normalized meshes as the agents, and its output is scored like an agent's model
(\cref{tab:supp-standard,fig:baselines}). \emph{cadrille-RL} follows the authors' test script with the released
checkpoint: 8{,}192 surface samples reduced to 256 furthest points and one greedy decoding. \emph{CAD-Recode}
(v1.5), its predecessor, is run the same way and left out of \cref{tab:baselines} for space: its shares of
structurally correct and of correct models are 2.2 and 0.0 on \bench scans, 0.6 and 0.0 on \abctw scans, and 6.8 and
0.0 on clean meshes. \emph{CADENA-RL} runs the authors' inference code at its default settings: an 8-view collage of
the target and greedy rollouts of at most 20 steps, a step being kept only if it improves the reward against the
target. \emph{CADFit}~\cite{nehme2026cadfit} extracts contours from its input and fails on open meshes, so scans are
first closed by alpha wrapping (alpha 1\%, offset 0.1\% of the bounding-box diagonal), which turns unseen regions
into thin skins. Every input gets six CPU cores and 90 minutes; when the time is up, the last program the search has
written is scored, and an input without a program counts as not correct. Within this budget CADFit returns a valid
solid for 65\% of the clean meshes and 40\% of the scans; 229 of the 382 scans end without a program, 223 of them by
the time limit. CADFather~\cite{savrasov2026cadfather} couples CADENA-RL with a 27B assistant model that does not
fit our shared hardware; we compare with its generator, CADENA-RL.

\begin{table}[t]
  \centering
  \footnotesize
  \setlength{\tabcolsep}{3pt}
  \begin{tabular}{@{}lccccc@{}}
    \toprule
    & \multicolumn{3}{c}{test, struct.\ correct /191} & DeepCAD & Fusion360 \\
    \cmidrule(lr){2-4}
    method & \mainscan & \sparsescan & clean & \multicolumn{2}{c}{IR\,\% / IoU (clean)} \\
    \midrule
    CADFit~\cite{nehme2026cadfit} & 3 & 5 & 84 & -- & -- \\
    CAD-Recode~\cite{rukhovich2025cadrecode} & 3 & 3 & 13 & 7.2 / 91.9 & 12.9 / 81.2 \\
    cadrille-RL~\cite{kolodiazhnyi2026cadrille} & 3 & 3 & 13 & 0.0 / 91.9 & 0.0 / 80.3 \\
    CADENA-RL~\cite{kabisov2026cadena} & 25 & 26 & 65 & 0.8 / 97.2 & 8.1 / 91.2 \\
    \base & 185 & 183 & 191 & 0.0 / 99.9 & 1.6 / 99.2 \\
    \ours & 186 & 183 & 191 & 0.0 / 99.9 & 2.4 / 98.6 \\
    \bottomrule
  \end{tabular}
  \caption{\textbf{Other methods on standard benchmarks.} Structurally correct predictions on the 191 test parts of
  \bench and \abctw (seed 0) and the CADENA protocol on standard test meshes (125 DeepCAD, 124 Fusion360 parts;
  invalidity ratio and mean IoU of valid predictions). CADFit was run on our test parts only.}
  \label{tab:supp-standard}
\end{table}

\paragraph{Global metrics and standard benchmarks.}
Under the CADENA protocol the three agent configurations are indistinguishable on the test scans (median
CD$\times10^3$ 0.24 for all, mean IoU 93.2--94.0, invalidity 1.0--2.6\%). On the clean DeepCAD and Fusion360 test
meshes, \ours matches \base on DeepCAD (IoU difference \ci{+0.00}{-0.00}{+0.01}) but misses our registered
non-inferiority margin of one IoU point on Fusion360 (\ci{-0.61}{-1.85}{+0.01}) because of two multi-body meshes, one
of which it joined with thin connectors. On the clean ground-truth meshes of our own test parts, \base has junction
errors in 8 of 112 \bench episodes, against 25 and 27 on the two scans of the same parts.

\begin{figure*}[t]
  \centering
  \includegraphics[width=0.76\linewidth]{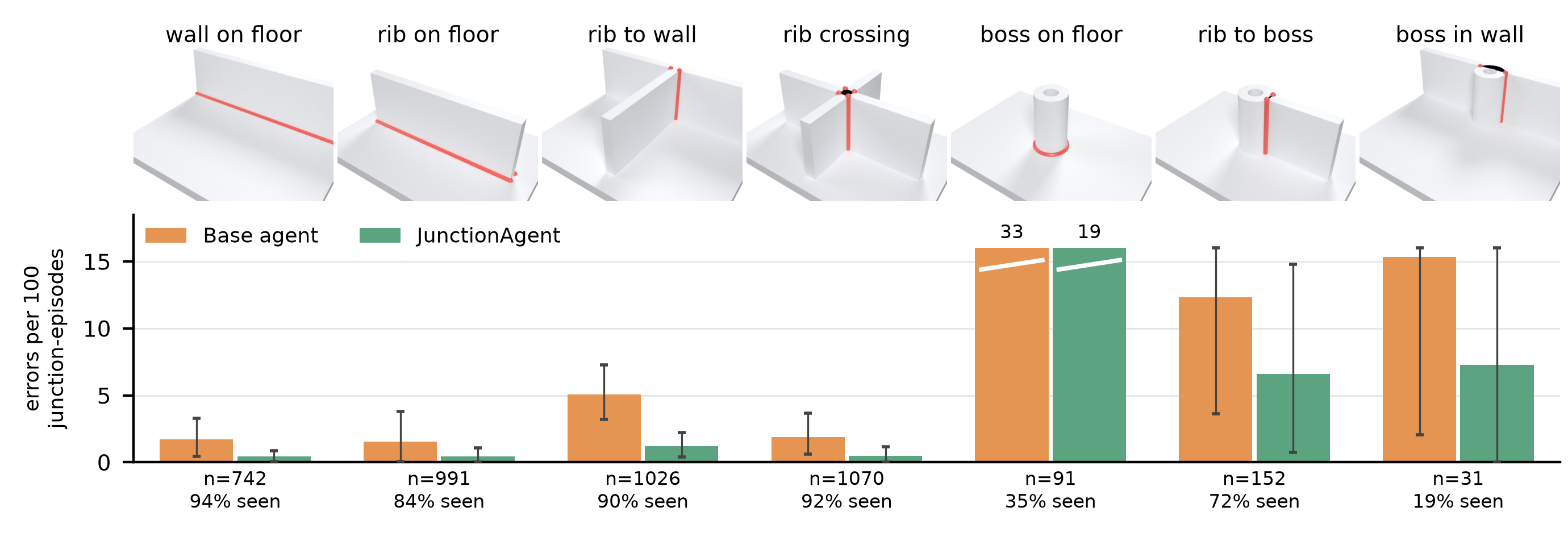}
  \caption{\textbf{Which junctions improve}, with sketches of the junction types (the sheets a
  junction joins are red). Junction errors per 100 junction-episodes on the \bench test split (both seeds and scans,
  448 pairs, 95\% intervals resampling parts); below each type, the number of ground-truth junctions and the share
  the \mainscan scan sees in full.}
  \label{fig:supp-jtypes}
\end{figure*}

\begin{figure*}[t]
  \centering
  \input{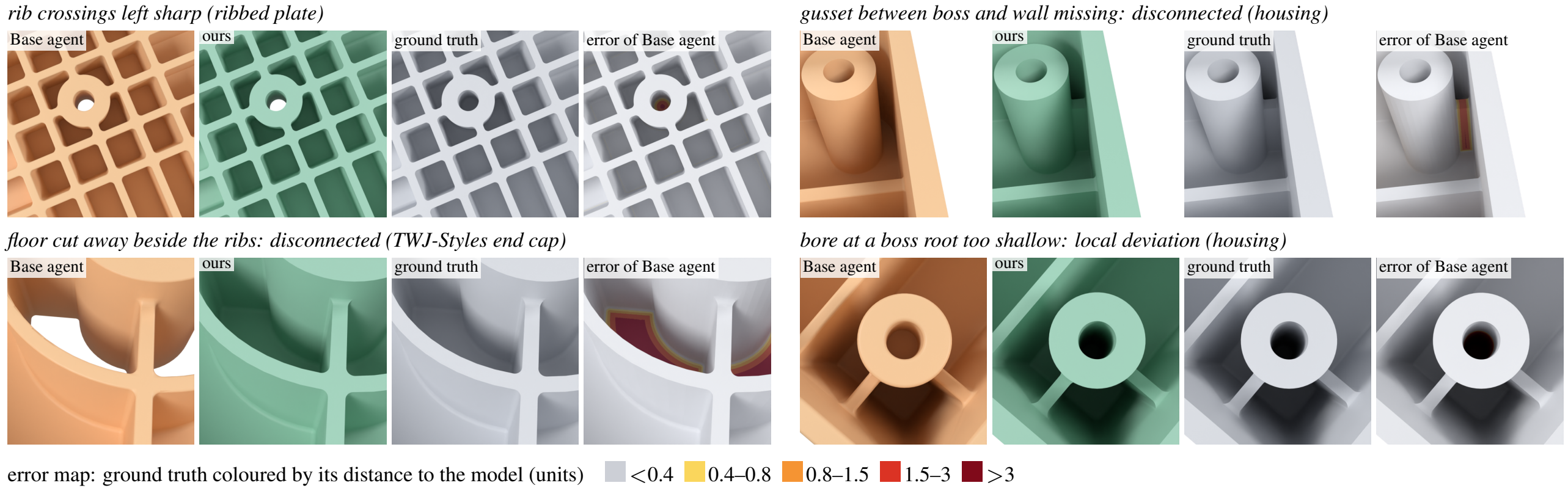}
  \caption{\textbf{Junction errors of the base agent that \ours does not make: not only fillets.} Fillets at rib
  crossings, a gusset that ties a boss to the wall, the floor beside two ribs, and the depth of a bore. Error maps
  colour the ground truth by its distance to the base agent's model. Test parts; the end cap is from \divbench.}
  \label{fig:supp-closeups}
\end{figure*}

\begin{figure*}[t]
  \centering
  {\scriptsize\newlength{\mpw}\setlength{\mpw}{0.7\linewidth}%
  \makebox[0.1555\mpw][c]{input scan}\makebox[0.1555\mpw][c]{\base}\makebox[0.1555\mpw][c]{\ours}%
  \makebox[0.1555\mpw][c]{ground truth}\makebox[0.1245\mpw][c]{\base}\makebox[0.1245\mpw][c]{\ours}%
  \makebox[0.1245\mpw][c]{truth}}\\[1pt]
  \includegraphics[width=0.7\linewidth]{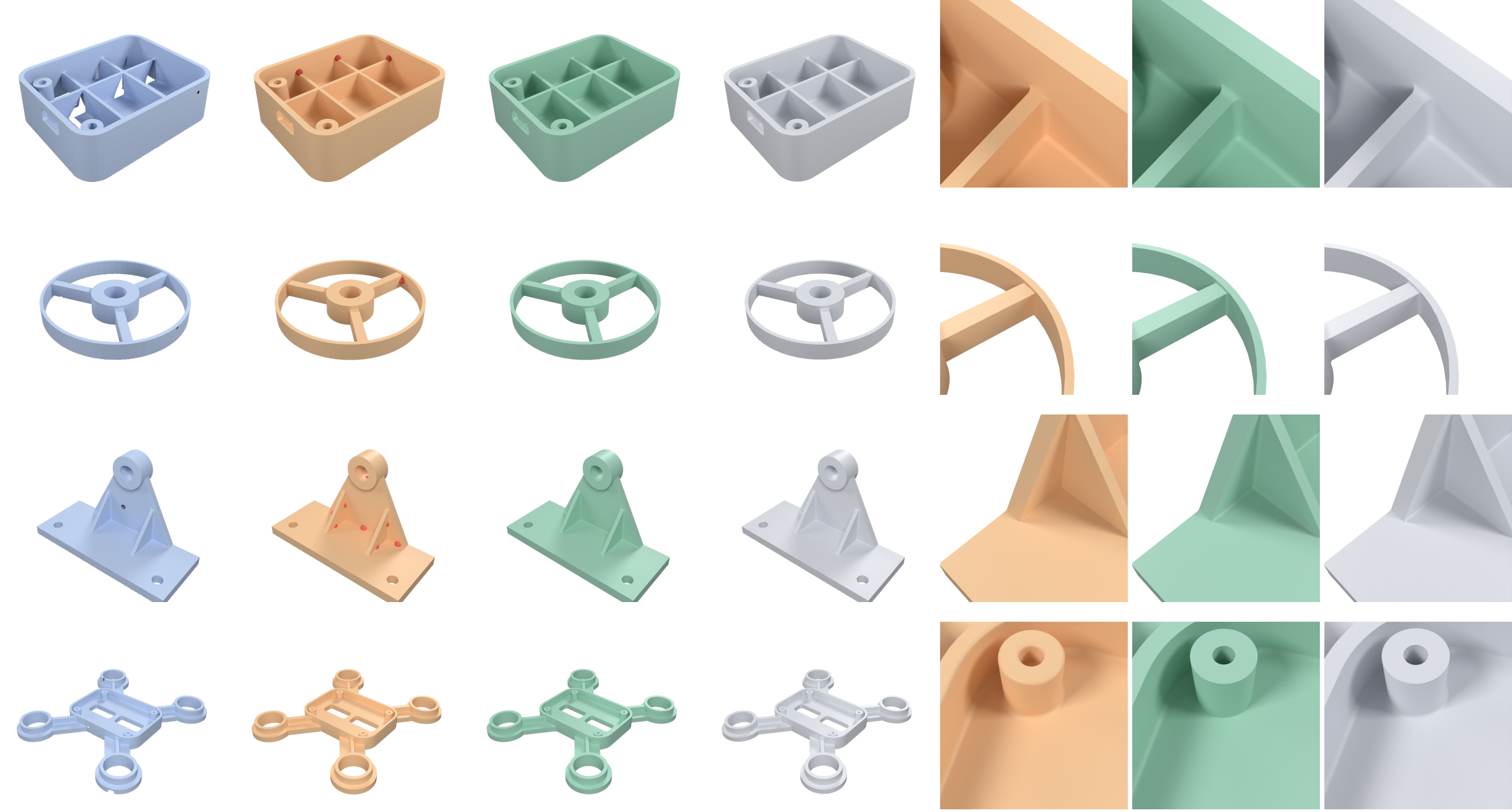}
  \caption{\textbf{More pairs: same scan, same agent, with and without junction evidence}, and close-ups of one
  junction each (last three columns). The models have similar mesh IoU (\eg 0.945 vs.\ 0.948, top row), but the base agent leaves
  junctions sharp where the scan and the design are filleted (red dots: junction errors; 10 vs.\ 0 in the top row):
  rib-to-wall corners of a housing (\bench), spoke roots of a wheel, gusset roots of a bearing bracket and standoff
  roots of an X-frame (\divbench). Test parts.}
  \label{fig:supp-qual}
\end{figure*}

\paragraph{Where the gain is.}
Pooling scans and seeds, the reduction grows with the level of the part (L2 \ci{-0.45}{-0.95}{-0.10}, L3
\ci{-1.11}{-2.24}{-0.12}, L4 \ci{-1.77}{-2.72}{-0.88} per episode; L4 never appeared in development). Most of the
gain is in missing fillets (\mainscan 29$\to$11 episodes, \sparsescan 36$\to$16); disconnections and local
deviations also decrease (31$\to$19 and 36$\to$27 episodes; \cref{fig:supp-closeups,fig:supp-qual}). Counting also the missing
fillets below one unit, the effect is larger (\ci{-1.93}{-3.08}{-0.98} and \ci{-2.03}{-3.42}{-0.70} per episode
under the two scans). By junction type (\cref{fig:supp-jtypes}), the error rate falls by 71--76\% where walls,
floors and ribs meet; bosses make up 6\% of all junctions and hold 35\% of the base agent's errors and 54\% of
\ours's (214$\to$117). Most of the boss errors that remain lie inside screw bores (102 of 117): the scan has no
point on the bottom of these narrow bores, so their depth is not in the input. \ours costs the same as \base: median
wall-clock time 14.1 vs.\ 14.9 minutes per episode, 0.72M vs.\ 0.65M input tokens (94\% served from cache), with
2.1 calls to \tool per episode.

\begin{figure*}[t]
  \centering
  \includegraphics[width=0.56\linewidth]{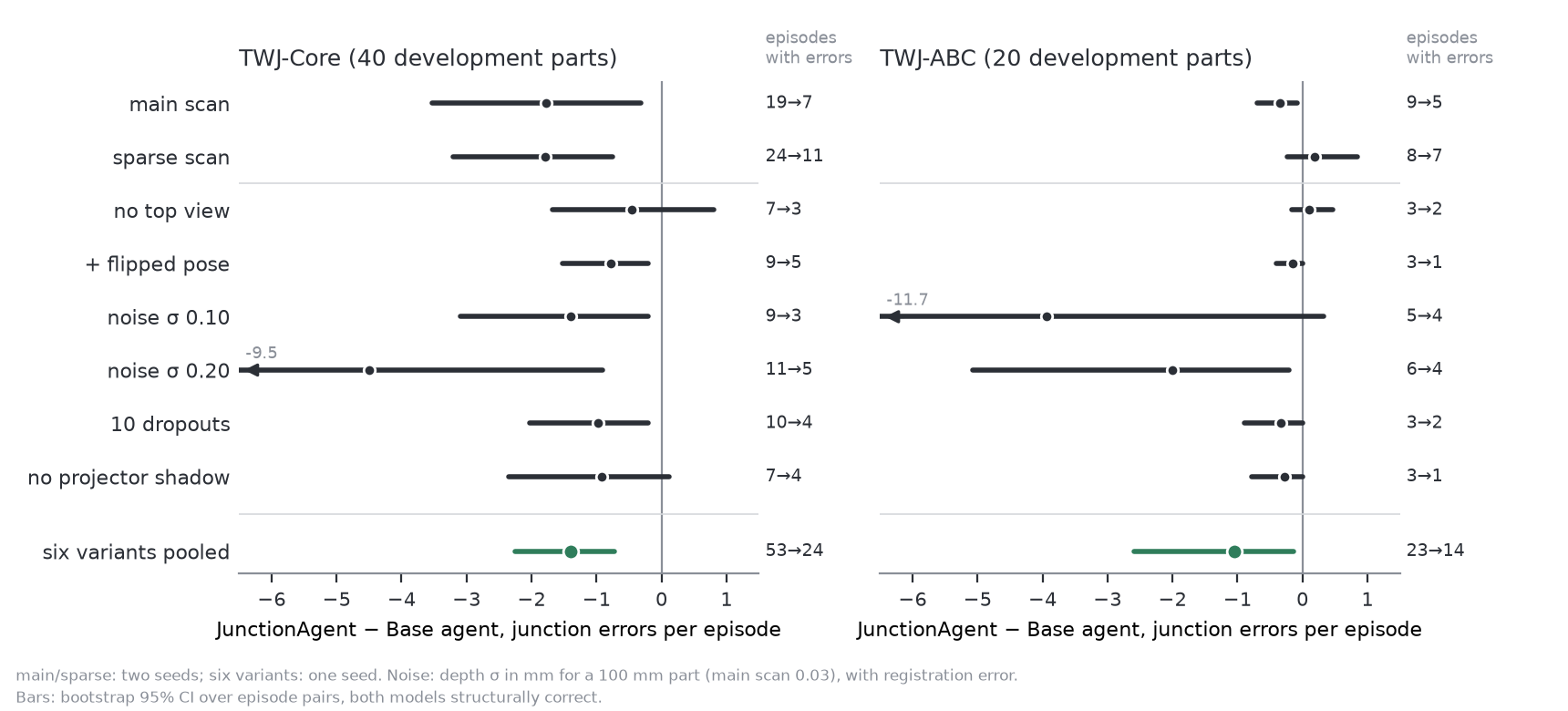}
  \caption{\textbf{Robustness to scan conditions} (development split; \base $\to$ \ours, junction errors per episode
  with 95\% bootstrap intervals; right column of each panel: episodes with errors).}
  \label{fig:robust}
\end{figure*}

\paragraph{Scan conditions.}
On the development split we varied the \mainscan scanner setting in six ways: no top view, an added upside-down
pose, two higher noise levels, ten dropouts, and no projector shadows (\cref{fig:robust}). \ours reduces junction
errors relative to \base under every variant, significantly in four of six on \bench; pooled over the six variants
the difference is \ci{-1.40}{-2.25}{-0.72} (53$\to$24 episodes with errors).

\paragraph{How reliable are the tool's verdicts?}
Replayed on the final models of \base on the development split, the tool's \st{ok} is reliable: 0.17\% of the
junctions it passes have a junction error (5 of 2{,}895). An \st{issue} is weaker evidence: 38\% of the flagged
junctions have one (206 of 547; the tool also flags fillets that are too small or too large, which the metric
does not count), 90\% for the reason ``the scan shows a fillet where the model is sharp'' (112 of 125), and on
\abctw only 24 of 337. A deviation check in a tube around the true seam certifies junctions as reliably as \st{ok}
verdicts do (H4), so we do not claim the verdicts as a stand-alone verifier.

\section{New parts, real parts and limits (Secs.~\ref{sec:general} and \ref{sec:limits})}
\label{sec:supp-general}

\paragraph{New parts and families.}
\label{sec:supp-div}
After the main test we generated 111 new \bench parts and ran \base and \ours with two seeds on both scans
(\cref{tab:main}b; \cref{sec:supp-protocol} gives the registered analysis). \Cref{tab:supp-families} breaks the
three later families down. On \divbench the registered first run gives \ci{-1.32}{-2.21}{-0.44} per episode, with
the gain under the \sparsescan scan and none detectable under the \mainscan scan; a second run replicates the pooled effect (\ci{-1.46}{-2.51}{-0.47}) with
the \mainscan scan now significant, so the split between the scans is not stable. The mean difference is negative
in all seven families, which have too few pairs to be tested on their own; wheels without holes in the web rest on
hub and rim, so the space under the web is never scanned, both agents fill it in, and these pairs fail the
structural check. On \impbench errors fall at blade roots on the disk (91 to 7) but hardly where blades meet the hub
(89 to 72): a backswept blade often meets the hub at one angle too acute and one too obtuse for the tool, which
measures corners between $25^\circ$ and $155^\circ$ (\cref{fig:imp}). Run on the same scans, cadrille, CAD-Recode
and CADENA returned valid solids for 44, 16 and 34 of 48 impeller inputs, one of them structurally correct.

\begin{table*}[t]
  \centering
  \footnotesize
  \setlength{\tabcolsep}{2.6pt}
  \begin{tabular}[t]{@{}lrcc@{}}
    \toprule
    \divbench & pairs & errors & $\Delta$/episode [95\%] \\
    \midrule
    motor end cap & 24 & 57$\to$23 & \ci{-1.42}{-3.04}{-0.04} \\
    heat sink & 24 & 14$\to$0 & \ci{-0.58}{-1.67}{0.00} \\
    radial cooler & 24 & 124$\to$52 & \ci{-3.00}{-6.50}{-0.38} \\
    wheel & 14 & 42$\to$1 & \ci{-2.93}{-6.43}{+0.07} \\
    bearing bracket & 24 & 16$\to$1 & \ci{-0.62}{-1.62}{+0.08} \\
    saddle clamp & 24 & 6$\to$0 & \ci{-0.25}{-0.75}{0.00} \\
    X-frame & 24 & 88$\to$62 & \ci{-1.08}{-5.21}{+3.12} \\
    \midrule
    \mainscan & 80 & 134$\to$107 & \ci{-0.34}{-1.36}{+0.79} \\
    \sparsescan & 78 & 213$\to$32 & \ci{-2.32}{-3.90}{-1.08} \\
    first run (registered) & 158 & 347$\to$139 & \ci{-1.32}{-2.21}{-0.44} \\
    second run & 157 & 361$\to$132 & \ci{-1.46}{-2.51}{-0.47} \\
    \bottomrule
  \end{tabular}\hfill
  \begin{tabular}[t]{@{}lrcc@{}}
    \toprule
    \impbench & pairs & errors & $\Delta$/episode [95\%] \\
    \midrule
    \mainscan & 48 & 58$\to$42 & \ci{-0.33}{-1.12}{+0.33} \\
    \sparsescan & 48 & 135$\to$39 & \ci{-2.00}{-3.62}{-0.56} \\
    all (registered) & 96 & 193$\to$81 & \ci{-1.17}{-2.32}{-0.25} \\
    all junctions & 96 & 551$\to$301 & \ci{-2.60}{-4.50}{-0.96} \\
    \midrule
    blade on disk & & 91$\to$7 & \\
    blade on hub & & 89$\to$72 & \\
    hub on disk & & 13$\to$2 & \\
    \bottomrule
  \end{tabular}\hfill
  \begin{tabular}[t]{@{}lrcc@{}}
    \toprule
    \ffbench & pairs & errors & $\Delta$/episode [95\%] \\
    \midrule
    \sparsescan & 47 & 86$\to$0 & \ci{-1.83}{-3.42}{-0.58} \\
    \lowscan & 48 & 56$\to$2 & \ci{-1.13}{-2.48}{-0.23} \\
    all (registered) & 95 & 142$\to$2 & \ci{-1.47}{-2.93}{-0.51} \\
    without one part$^*$ & 91 & 86$\to$2 & \ci{-0.92}{-1.53}{-0.39} \\
    \midrule
    main blade roots & & 94$\to$0 & \\
    splitter roots & & 43$\to$0 & \\
    nose tube & & 5$\to$2 & \\
    \bottomrule
  \end{tabular}
  \caption{\textbf{The families written after the method was frozen}, \base$\to$\ours: junction errors in pairs where
  both models are structurally correct, both scans and seeds unless stated (\divbench: first run). Intervals
  resample pairs on \divbench and whole parts on the impellers, as registered. \emph{All junctions} also counts
  missing fillets below one unit. $^*$Without the part with the most errors (post hoc).}
  \label{tab:supp-families}
\end{table*}

\begin{figure*}[t]
  \centering
  \input{figures/imp_fig}
  \caption{\textbf{Curved blades} (\impbench test inputs, \sparsescan). (a) The learned methods do not recover the
  impeller; \base does but leaves the blade roots sharp (red dots: missing fillets), and \ours fillets them as the
  ground truth does. The closed impeller is shown with everything above 80\% of the blade height removed, which takes
  the shroud off; its scan reaches little of the blade passages. (b) A blade root of each input up close. The inputs
  are those with the largest difference between the two agents at their level; over all 96 pairs, errors fall from
  193 to 81 and the agents tie on 72.}
  \label{fig:imp}
\end{figure*}

\begin{figure*}[t]
  \centering
  \input{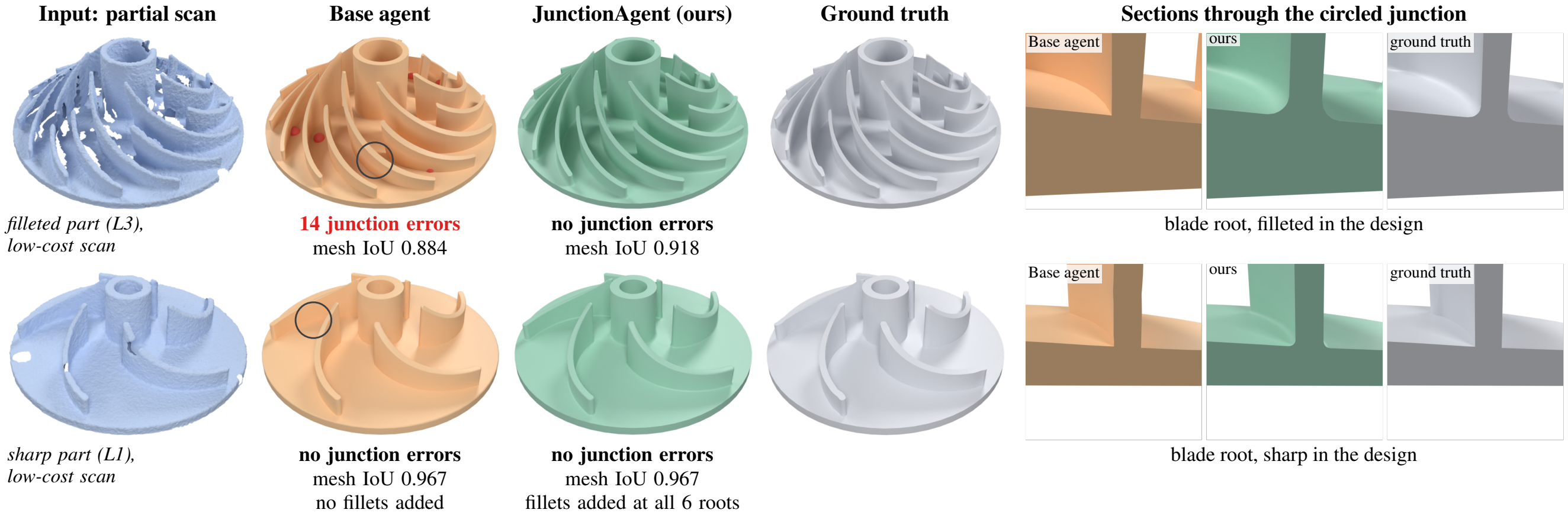}
  \caption{\textbf{Twisted blades under the low-cost scan: a gain and a failure.} Top: a filleted part whose blade
  roots \base leaves sharp (red dots). Bottom: a part designed without fillets where \ours, following the tool's
  false \st{issue} flags, fillets every blade root (sections), which the junction metric does not count.}
  \label{fig:supp-ff}
\end{figure*}

\paragraph{Twisted blades and the low-cost scanner.}
\label{sec:supp-ff}\label{sec:supp-lowq}
On \ffbench every error of \base is a missing fillet: in 18 of the 75 pairs on filleted parts it leaves blade roots
sharp, \ours in none. But the tool cannot check what \ours builds there. Once a root is filleted, the B-spline blend
lies between blade and hub and the junction drops out of the tool's list; read back after the test, the root
fillets of \ours are 1.06 times the design radius in the median under the \sparsescan scan and 1.34 times under the
\lowscan scan. On the five sharp parts under the \lowscan scan the tool raised \st{issue} at 65 of 67 junctions, and
\ours filleted 81 of the 82 junctions of its ten episodes (\cref{fig:supp-ff}), which the junction tests do not
count. Under that scan the gain therefore reflects that most parts are filleted, not evidence from the scan, and
\cref{tab:main}b reports the \sparsescan scan alone. The \lowscan setting imitates an entry-level handheld scanner
(three times the sample spacing, five times the depth noise, coarser meshing; \cref{tab:supp-scan}). On the \bench
test split the registered gain does not hold under it (\cref{tab:supp-lowq}): its meshing rounds sharp corners to
$r\approx2$ and reads fillets below one unit about 2.8 times too large, so on the ground-truth model itself the
frozen tool raises 14 false issues per part, against 2--3 with the other scans. \ours still removes most
disconnections (18$\to$5) and missing fillets (54$\to$21) but adds local deviations at fillets below one unit
(167$\to$201). We then changed the tool (v0.4): a calibration of the scanner on concave corners of known radius,
and B-spline blends kept in the tool's list. Neither registered hypothesis for it holds: under the \lowscan scan it
makes as many junction errors as \base on new \bench parts (530 and 518, \ci{-0.11}{-1.70}{+1.31}), and on new
\ffbench parts it does not build blade-root radii closer to the design than v0.3 (\ci{+0.04}{-0.03}{+0.12} in
$|\ln(r_\text{built}/r_\text{design})|$), although it removes the over-sizing under the \lowscan scan (median 1.33
to 0.92 of the design radius). Most errors under that scan are material missing deeper than any fillet, which
better corner readings cannot repair. All results of the paper use v0.3.

\begin{table}[t]
  \centering
  \footnotesize
  \setlength{\tabcolsep}{3pt}
  \begin{tabular}{@{}lrcc@{}}
    \toprule
    \multicolumn{4}{@{}l}{(a) \base$\to$\ours, \lowscan scan, seed 0} \\
    & pairs & errors & $\Delta$/episode [95\% CI] \\
    \midrule
    \bench (registered) & 108 & 357$\to$297 & \ci{-0.56}{-1.57}{+0.46} \\
    \divbench & 75 & 190$\to$147 & \ci{-0.57}{-1.72}{+0.40} \\
    \impbench & 19 & 34$\to$29 & \ci{-0.26}{-1.84}{+1.21} \\
    \midrule
    \multicolumn{4}{@{}l}{(b) Frozen tool on the ground truth (112 \bench parts)} \\
    & \mainscan & \sparsescan & \lowscan \\
    \midrule
    false issues per part & 3.0 & 2.4 & 14.4 \\
    scan radius / true, $r<1$ & 1.22 & 1.26 & 2.76 \\
    scan radius / true, $1\le r<2$ & 1.07 & 1.08 & 1.67 \\
    scan radius at sharp corners & 0.55 & 0.71 & 2.20 \\
    blur floor (convex edges) & 0.53 & 0.56 & 0.91 \\
    \bottomrule
  \end{tabular}
  \caption{\textbf{Low-cost scanner.} (a) Junction errors in pairs where both models are structurally correct. (b)
  Medians, lengths in units; every \st{issue} on the ground truth is a false alarm. \bench has only 14 sharp
  corners; on the 358 of the \divbench test parts the scan radius is 0.55, 0.41 and 1.90.}
  \label{tab:supp-lowq}
\end{table}

\paragraph{Real parts (\abctw).}
\label{sec:supp-abc}
On \abctw no comparison is significant (\cref{tab:supp-abc}), on the test split or on the held-out parts. About a
quarter of the episodes of either agent have junction errors, but of a kind the tool rarely points to: of \base's
315 junction errors on the test split, 257 are local deviations, 44 missing fillets and 14 disconnections (\bench:
151, 431 and 33; 0.2 missing fillets or disconnections per episode against 1.0), and on the clean meshes of the same parts \base makes no junction error at all. One author checked
96 junctions of test episodes in sections, blind to the agent and to the metric's verdict: of 50 junctions flagged
as local deviations, the junction's own shape is wrong at 23 (a step, pocket or lip that is missing or misplaced), a
fillet is missing at 4, the deviation lies beside the junction at 12, and no error is visible at 11. The junction
metric is thus less reliable on real parts than on procedural ones, and most of what it flags there are errors of
the part's local shape. Fillets are missed where they are small, and real parts have few small ones: on \bench,
fillets of 1--2 units are 43\% of the junction-episodes and \base misses 5.4\% of them; on \abctw the median fillet
has 4.5 units and fillets of 1--2 units are 8\%, on 15 parts, where the missing rate falls from 12.7\% to 5.7\% with
an interval that includes zero. \abctw therefore neither shows nor rules out a gain on real parts. Half of the blend
faces of its parts (1{,}148 of 2{,}149) are convex rounds on outer edges, which are not junctions (24 of 8{,}205 on
\bench); \cref{sec:supp-edges} covers them.

\begin{table}[t]
  \centering
  \footnotesize
  \setlength{\tabcolsep}{3pt}
  \begin{tabular}{@{}llrcc@{}}
    \toprule
    comparison & scan & pairs & err.\ ep. & $\Delta$/episode [95\% CI] \\
    \midrule
    \multirow{2}{*}{Base $\to$ Ours} & \mainscan & 142 & 32$\to$29 & \ci{-0.19}{-0.55}{+0.12} \\
    & \sparsescan & 138 & 37$\to$40 & \ci{-0.07}{-0.38}{+0.22} \\
    \multirow{2}{*}{+Probes $\to$ Ours} & \mainscan & 145 & 30$\to$31 & \ci{-0.10}{-0.48}{+0.23} \\
    & \sparsescan & 142 & 39$\to$42 & \ci{-0.03}{-0.30}{+0.24} \\
    \multirow{2}{*}{Base $\to$ +Probes} & \mainscan & 144 & 34$\to$30 & \ci{-0.10}{-0.36}{+0.13} \\
    & \sparsescan & 138 & 37$\to$38 & \ci{-0.05}{-0.37}{+0.22} \\
    \midrule
    Base $\to$ Ours, held-out$^\ddagger$ & both & 201 & 59$\to$53 & \ci{-0.18}{-0.59}{+0.20} \\
    \bottomrule
  \end{tabular}
  \caption{\textbf{Real parts}: junction errors on the 79 test parts of \abctw, as in \cref{tab:main}a, and on its
  63 held-out parts. No comparison is significant. $^\ddagger$Without the endpoint excluded in
  \cref{sec:supp-protocol}.}
  \label{tab:supp-abc}
\end{table}

\paragraph{Real solid parts with complex junctions.}
\label{sec:supp-cj}
\twj tests junctions between thin sheets. To see whether junctions away from thin walls (corner patches where three
or more blends meet, blends between curved faces, free-form blends) cause the errors our tool addresses, we
collected 40 real solid parts with 161 such junctions. The junction graph does not apply to them, so each annotated
junction is scored inside a ball around it: it is wrong when the two-sided 95th-percentile distance between
prediction and ground truth in the ball exceeds a tolerance tied to its smallest blend radius, or when the median
normal error on its blend faces is at least $12^\circ$. In the registered comparison (two seeds, both scans) the
difference in such errors per episode, \ours minus \base, is \ci{+0.07}{-0.13}{+0.31}: no detectable effect. On clean meshes
\base gets every complex junction right; under the scans, 5.3\% of the junctions seen to at least 90\% are wrong,
against 39\% of those seen to less than half. Whether the agent gets a complex junction right thus depends on
whether the scan shows it, not on how complex it is; the blends of these parts are well above the scan's
resolution (median 4.1 units), so junction evidence has little to correct.

\paragraph{Variants that did not help, and the errors that remain.}
\label{sec:supp-fillet}\label{sec:supp-residual}
\Cref{tab:ablation} lists the variants of the tool's report and of the agent loop. Because OCCT fillets fail about
once per episode, we built a tool that fillets the junctions the agent names and retries in other orders or with
smaller radii when the kernel refuses. It passed its registered rule on the development split
(\ci{-0.21}{-0.50}{-0.01}) but \emph{increased} junction errors on the held-out split (H3:
\ci{+0.48}{+0.10}{+0.87}), although kernel failures fell from 0.63 to 0.03 per episode: handing fillets to a tool
appears to remove the step in which the agent, filleting junction by junction, also repairs them. The errors \ours
leaves are concentrated: on the held-out split, three \bench parts account for 42\% of them, and 83\% lie at partly
seen or occluded junctions, typically boss roots at the bottom of deep pockets or corners of side openings
(\cref{fig:supp-resid}). They are not random slips: when one seed errs on an input, the other errs on it in
60--90\% of cases, so picking the better of several runs has little room; nor do they yield to more views (17
instead of 6 lower the error rate from 0.63 to 0.34 per episode, with an interval that includes zero). On \divbench
the remaining errors are of another kind: 76\% lie at fully seen junctions, and 82 of the 100 missing fillets are
just above the cut-off of one unit ($1\le r<1.25$), at the limit of what the scans resolve. On one X-frame \ours
keeps 32 corner fillets of $r\approx1.2$ sharp in both seeds, where \base fillets every concave edge by default.

\paragraph{What the evaluation does not cover.}
\label{sec:supp-scope}
All scans come from one simulated scanner; real devices are untested. All agent results use one model. Editability
is not measured: in the demonstration of \cref{sec:supp-beyond}, 15 of 22 parameter edits rebuilt. On real parts,
the junction metric is less reliable than on procedural ones, and the gain of \oursedge comes from part of the
parts and costs about 15\% more time (\cref{sec:supp-edges}).

\begin{table}[t]
  \centering
  \footnotesize
  \setlength{\tabcolsep}{3pt}
  \begin{tabular}{@{}llrl@{}}
    \toprule
    variant & split & pairs & $\Delta$ errors / episode [95\% CI] \\
    \midrule
    no visibility states & dev & 160 & \ci{+0.05}{-0.09}{+0.17} \\
    text only, no images & dev & 160 & \ci{-0.13}{-0.32}{+0.06} \\
    + junction families & dev\textsuperscript{$*$} & 39 & \ci{+0.56}{-0.03}{+1.44} \\
    + parameter refinement & dev\textsuperscript{$*$} & 39 & \ci{-0.56}{-1.44}{+0.03} \\
    + submit gate & dev & 160 & \ci{+0.10}{-0.10}{+0.32} \\
    + fillet scheduling & dev & 160 & \ci{-0.21}{-0.50}{-0.01} \\
    + fillet scheduling & held-out & 438 & \ci{+0.48}{+0.10}{+0.87} \\
    \bottomrule
  \end{tabular}
  \caption{\textbf{Ablations} on \bench (both scans and seeds pooled unless marked), each paired against the
  configuration it modifies. $^*$Single seed, \sparsescan scan, chained (families vs.\ \ours, refinement vs.\
  families).}
  \label{tab:ablation}
\end{table}

\begin{figure}[t]
  \centering
  {\scriptsize\makebox[0.333\linewidth][c]{ground truth, errors in red}\makebox[0.333\linewidth][c]{\sparsescan input scan}\makebox[0.333\linewidth][c]{\ours}}\\[1pt]
  \includegraphics[width=\linewidth]{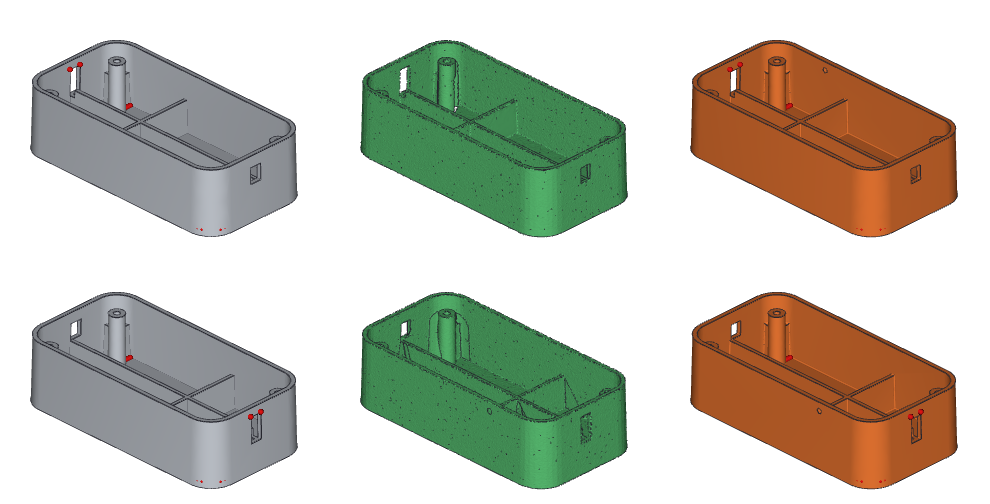}\\[2mm]
  \setlength{\tabcolsep}{1pt}
  \begin{tabular}{@{}cccc@{}}
    \scriptsize input scan, cut open & \scriptsize \base & \scriptsize \ours & \scriptsize ground truth\\
    \includegraphics[width=0.243\linewidth]{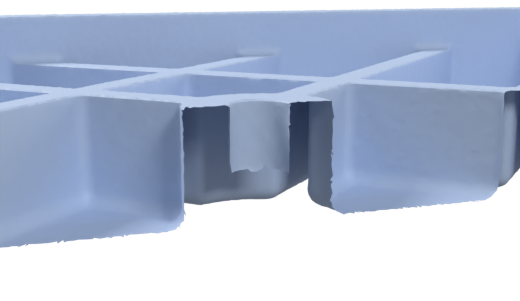} & \includegraphics[width=0.243\linewidth]{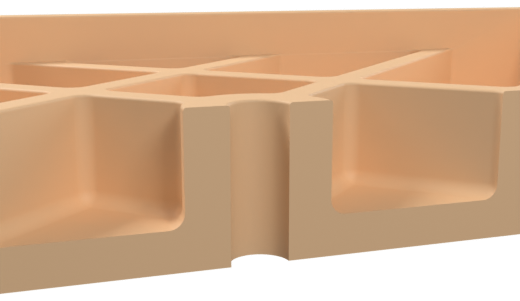} &
    \includegraphics[width=0.243\linewidth]{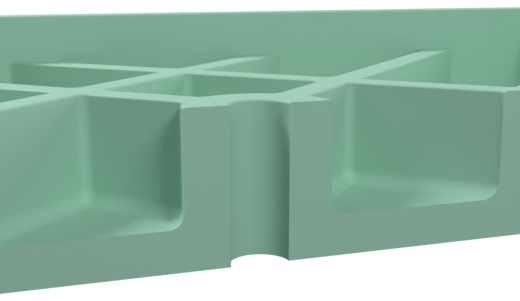} & \includegraphics[width=0.243\linewidth]{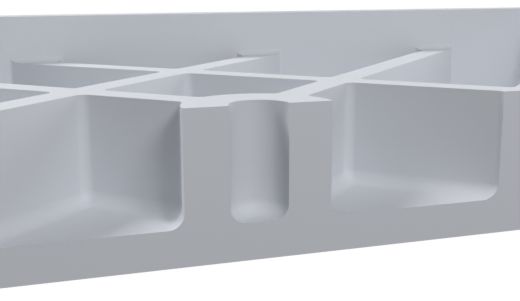}
  \end{tabular}
  \caption{\textbf{Errors that remain with \ours.} Top: a held-out housing from two sides; the errors sit at the
  corners of side openings and at a boss root, where the scan has little or no data. Bottom: a screw bore cut through its axis; both agents drill through
  the floor where the ground truth has a blind bore, on whose bottom the input scan has no point.}
  \label{fig:supp-resid}
\end{figure}

\section{Review, junction list or scan evidence (Sec.~\ref{sec:ablation})}
\label{sec:supp-mech}

The instructions of \ours differ from those of \probes not only by the description of the junction tool but also by
one sentence that tells the agent to work through its junctions. Two registered tests separate the instruction, the
enumeration of junctions and the evidence the tool reads off the scan.

\paragraph{Configurations.}
All share the agent, the budgets and the tools of \probes. \emph{Review instruction}: \probes with the sentence of
\ours rewritten so that it does not depend on the tool: ``Global scores barely react to errors at junctions (a
missing fillet, a rib that stops short of a wall, a wrong local thickness), so once the overall shape is right, go
through the junctions of your model one by one, wherever walls, floors, ribs and bosses meet: check each junction
against the target yourself (\texttt{section} cuts the target wherever you ask), fix the junctions the target
contradicts, look for sheets that almost touch but are not joined and for target regions your model does not
explain, and decide junctions the target does not show, or shows too coarsely to resolve, from the design intent of
the rest of the part.'' \emph{Review + list} (the ``review without evidence'' of \cref{tab:mech}): in addition a tool
that returns the junction graph of the candidate from the extractor of \ours (junction numbers, kinds, model radii,
seams filleted only in part and near-miss gaps, with an overview image) and nothing about the scan: no visibility,
scan radii, wall offsets, misfit, unexplained regions, verdicts or section plots. The two new instructions were
written once and tried only for technical function on three development parts.

\paragraph{Test 1: four configurations side by side.}
On the 112 test parts of \bench (both scans, two runs; the second without \probes) and the 84 test parts of
\divbench (one run), all configurations of an input ran side by side on one API endpoint; none is paired with an
episode of an earlier test. Registered hypotheses, on \bench: \ours makes fewer junction errors than the review
instruction (H14) and than review + list (H15). Neither is supported (\cref{tab:supp-mech}). The review instruction
alone removes two thirds of the junction errors of \probes (359 to 116 in 224 pairs, \ci{-1.09}{-1.67}{-0.58}),
and \ours is not detectably better than it
(\ci{-0.06}{-0.20}{+0.07}) nor than review + list (\ci{+0.05}{-0.03}{+0.13}); the outcome is the same when episodes
cut short by the API are dropped instead of re-run. The instruction removes missing fillets above all; local
deviations are not reduced by any configuration. \probes and \ours repeat their earlier results (1.50 and 0.48
errors per episode in the main test on the same inputs, 1.60 and 0.40 here).
With the instruction alone the agent cuts 9.5 sections per episode instead of 6.0, and an episode takes 3.2 minutes
longer than with \probes (\ci{+3.2}{+2.5}{+4.0}; 33\%) and uses 58\% more input tokens. \ours calls its tool 2.1 times,
cuts about as many sections as \probes and takes as long (\ci{-0.2}{-0.7}{+0.3} minutes); against the instruction
alone it saves 3.3 minutes (\ci{-3.3}{-3.9}{-2.8}; 26\%) and 31\% of the input tokens (cost comparisons computed
after the test).

On \divbench \ours makes more errors than both controls. The additional errors are missing fillets, concentrated in
a few episodes of parts whose fillets have radii of 1.04--1.18 units: just above the size from which a missing
fillet counts, and at the limit of what the scans resolve. There the tool raised no issue and the agent submitted
the junctions sharp; with the instruction or the list, the agent filleted them. The two controls get these fillets
right for a reason that is a fault elsewhere: they fillet nearly every junction, also on parts designed without
fillets.

\begin{table*}[t]
  \centering
  \footnotesize
  \setlength{\tabcolsep}{2.5pt}
  \begin{tabular}{@{}lrcccccrccccc@{}}
    \toprule
    & \multicolumn{6}{c}{\bench (224 inputs, two runs)} & \multicolumn{6}{c}{\divbench (168 inputs)} \\
    \cmidrule(lr){2-7}\cmidrule(l){8-13}
    & & \multicolumn{2}{c}{junction errors} & correct & & tokens & & errors & correct & & tokens & sharp, \\
    (a) configuration & episodes & total & $\Delta$ to \ours & (\%) & minutes & (M) & episodes & total & (\%) & minutes & (M) & filleted (\%) \\
    \midrule
    \probes & 224 & 359 & \ci{-1.22}{-1.93}{-0.65} & 68.8 & 9.8 & 0.85 & 159 & 200 & 76.2 & 8.5 & 0.79 & 37 \\
    + review instruction & 448 & 205 & \ci{-0.06}{-0.20}{+0.07} & 84.6 & 13.0 & 1.33 & 159 & 62 & 82.7 & 11.7 & 1.27 & 84 \\
    + review + list & 448 & 156 & \ci{+0.05}{-0.03}{+0.13} & 87.7 & 12.2 & 1.25 & 159 & 60 & 83.3 & 11.6 & 1.29 & 86 \\
    \ours & 448 & 177 & & 85.9 & 9.6 & 0.91 & 159 & 172 & 76.8 & 8.9 & 0.89 & 14 \\
    \bottomrule
  \end{tabular}\\[5pt]
  \begin{tabular}{@{}llrrcccccc@{}}
    \toprule
    & (b) review + list against \base & pairs & parts & junction errors & $\Delta$/episode [95\% CI] & 99\% CI & correct (\%) & minutes & tokens (M) \\
    \midrule
    H16 & \bench, new parts & 222 & 111 & 283 $\to$ 155 & \ci{-0.58}{-1.03}{-0.11} & $[-1.17,+0.02]$ & 75.2 $\to$ 83.8 & 13.7 $\to$ 17.2 & 0.88 $\to$ 1.52 \\
    H17 & \impbench & 96 & 24 & 209 $\to$ 9 & \ci{-2.08}{-3.55}{-0.88} & $[-4.15,-0.63]$ & 72.9 $\to$ 99.0 & 14.5 $\to$ 20.6 & 0.96 $\to$ 1.89 \\
    H18 & \ffbench & 48 & 24 & 137 $\to$ 0 & \ci{-2.85}{-4.81}{-1.08} & $[-5.75,-0.71]$ & 75.0 $\to$ 100 & 21.3 $\to$ 26.9 & 1.61 $\to$ 2.64 \\
    H19 & \bench test & 224 & 112 & 291 $\to$ 89 & \ci{-0.90}{-1.50}{-0.41} & $[-1.74,-0.28]$ & 77.7 $\to$ 84.4 & 12.9 $\to$ 16.0 & 0.94 $\to$ 1.41 \\
    H20 & \divbench & 158 & 79 & 387 $\to$ 82 & \ci{-1.93}{-3.15}{-0.94} & $[-3.49,-0.72]$ & 73.2 $\to$ 81.5 & 12.2 $\to$ 16.9 & 0.82 $\to$ 1.48 \\
    --- & \abctw & 142 & 73 & 163 $\to$ 172 & \ci{+0.06}{-0.19}{+0.30} & & 67.1 $\to$ 69.6 & 14.1 $\to$ 17.3 & 1.23 $\to$ 1.85 \\
    \bottomrule
  \end{tabular}
  \caption{\textbf{The two control tests.} (a) Test 1: four configurations run side by side on the same inputs.
  Junction errors of the structurally correct episodes and the mean paired difference per episode from each
  configuration to \ours on \bench (448 pairs, 224 for \probes; H14 and H15 are the second and third row); on
  \divbench the differences to \ours are \ci{-0.18}{-0.76}{+0.44}, \ci{+0.70}{+0.07}{+1.68} and
  \ci{+0.70}{+0.13}{+1.67}. Correct models as a share of all inputs; mean minutes and input tokens per episode; share
  of the junctions of the 21 parts designed without fillets that the model fillets. (b) Test 2, a separate series of
  runs: review + list side by side with its own \base on each test set (H16--H20 registered, \abctw descriptive).}
  \label{tab:supp-mech}
\end{table*}

\paragraph{Test 2: the review without evidence as a method.}
\label{sec:supp-list}
If review + list removed as many errors everywhere, the simpler configuration could replace \ours. We ran it,
unchanged, side by side with \base on every other test set, each input with both configurations in the same batch
and on the same endpoint. Registered hypotheses, each judged on its own: review + list makes fewer junction errors
than \base on the second held-out split of \bench (H16), on \impbench (H17), on \ffbench (\sparsescan scan, H18), on the \bench test
split (H19) and on \divbench (H20). The registration also stated how the outcome would be read: if all five held and
review + list was nowhere worse than \ours, it would replace \ours; if it added fillets at sharp junctions, that
would be reported as the cost of a review without evidence and not be hidden behind the junction metric, which does
not count it. All five hypotheses hold under the registered 95\% rule (\cref{tab:supp-mech}b); the Bonferroni (99\%)
interval of H16 includes zero. On \abctw there is no detectable effect, as for \ours. Against the earlier episodes of
\ours on the same inputs, which did not run side by side, its junction errors do not differ detectably on five of
the six sets and are fewer on \impbench (31 to 9, \ci{-0.46}{-0.96}{-0.02}). An episode takes 24--42\% more
time than with \base and 50--97\% more input tokens; in the tests of \cref{tab:main}, \ours took between 3\% less
and 3\% more time than its \base, except on \ffbench (32\% more).

\begin{figure*}[t]
  \centering
  \includegraphics[width=\linewidth]{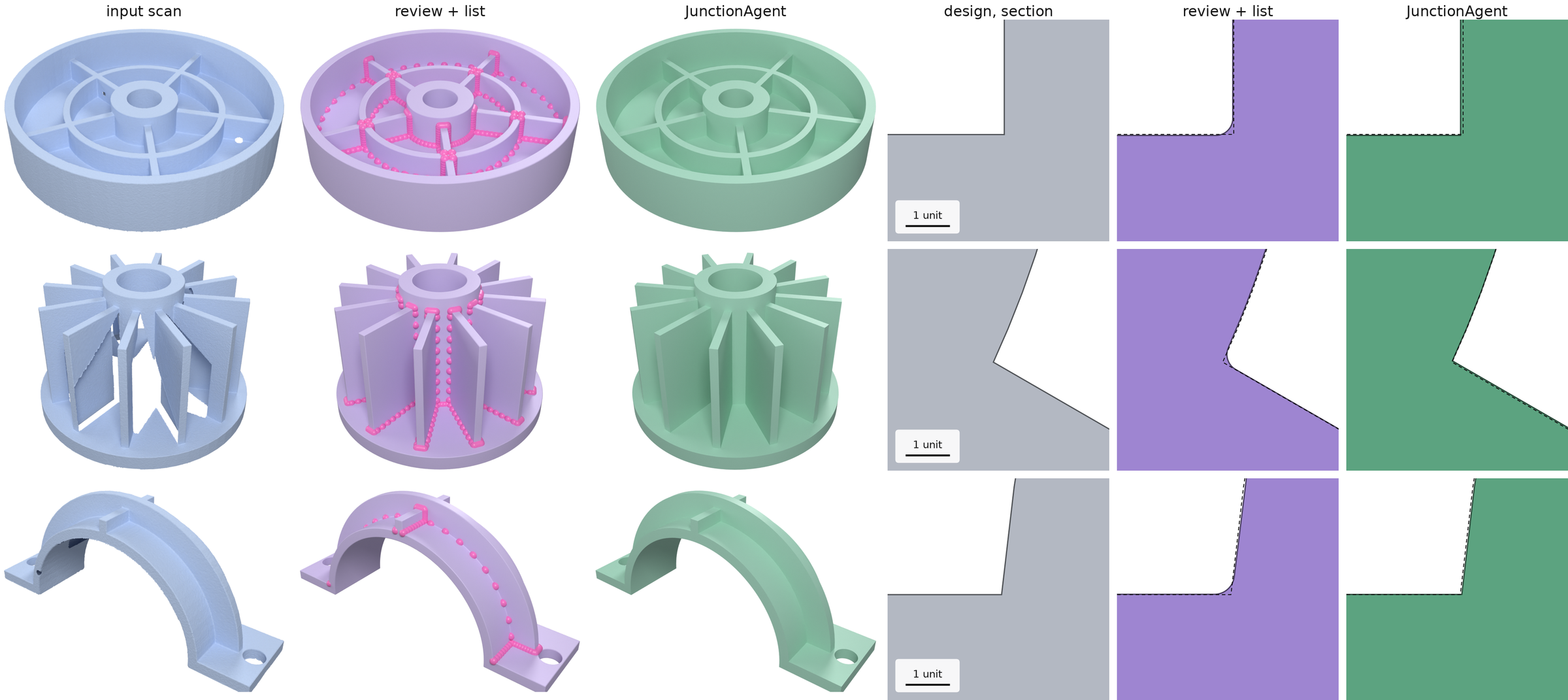}
  \caption{\textbf{A review without the tool fillets by default; with junction evidence the agent keeps sharp junctions
  sharp.} Three \divbench parts designed without fillets, in test 1, where the configurations ran side by side on the
  same scan. Left: the input scan and the models of review + list and of \ours; dots follow every junction at which
  the model has a fillet: all 36, 25 and 7 junctions for review + list (and for the instruction alone), none for
  \ours. Right: the design and both models cut across one such junction (dashed: the design). The fillets cut here
  have radii of 0.4--0.45 units, below what the scan resolves, and the junction metric does not count them. The
  parts were chosen for illustration; \cref{tab:supp-sharp} gives the shares over all parts.}
  \label{fig:supp-sharpsec}
\end{figure*}

\paragraph{Fillets where the design is sharp.}
\label{sec:supp-decisions}
The junction metric counts a missing fillet, not an added one. We therefore read the fillets at the junctions of the
parts designed without fillets from the blend faces of every submitted model: a junction counts as filleted when
the model has a concave blend face of any radius within $2t+r$ of the junction's seam
(\cref{tab:supp-sharp,fig:supp-sharpsec}). This reading was registered for the impellers and applied in the same
way to the other sets after the tests; it has not been validated against independent labels. As a sanity check,
where a submitted program contains no fillet operation the reading finds no fillet (27 of 27 such episodes of \base
on \divbench, 33 of 33 of \ours). An earlier reading, which matched the junctions of the model to those of the
design and counted fillets from one unit, lost most of these fillets, because a model that fillets a sharp design
often no longer matches its junction graph; we do not use it.

Run side by side in test 1, the instruction alone fillets 84\% of the junctions of the 21 sharp \divbench parts and
review + list 86\%, against 37\% for \probes and 14\% for \ours (\ours to the two controls:
\ci{+11.0}{+6.1}{+17.6} and \ci{+11.4}{+7.0}{+17.1} junctions per episode); of the 42 programs, 31 and 36 call a
fillet operation with the two controls, 15 with \probes and 9 with \ours. In test 2, review + list fillets 77--99\%
of these junctions on every set, 90\% in all, where the \base beside it fillets 34\%. In the tests of
\cref{tab:main}, \ours fillets 33\% of these junctions and its \base 45\%. The two halves of \cref{tab:supp-sharp}
come from different runs, which is why \divbench appears with two pairs of shares (27 to 83\% and 35 to 18\%) next to
the side-by-side 86\% and 14\%. The fillets are small (median radius 0.55--0.7 units; 101 of 1{,}551 reach one
unit for review + list, against 3 of 592 for \base). Counting fillets of one unit or more at sharp junctions and
radii off by more than a factor of two as errors too, review + list still makes fewer errors than \base on \bench
(\ci{-0.88}{-1.50}{-0.38}) and \divbench (\ci{-1.75}{-2.98}{-0.74}), but no longer detectably on the held-out split
(\ci{-0.45}{-1.03}{+0.15}), where it adds 57 such fillets and \base none.

\begin{table}[t]
  \centering
  \footnotesize
  \setlength{\tabcolsep}{2.6pt}
  \resizebox{\linewidth}{!}{%
  \begin{tabular}{@{}lrcccc@{}}
    \toprule
    & & \multicolumn{2}{c}{review + list (test 2)} & \multicolumn{2}{c}{\ours (\cref{tab:main})} \\
    \cmidrule(lr){3-4}\cmidrule(l){5-6}
    set & parts & filleted & $\Delta$/episode & filleted & $\Delta$/episode \\
    \midrule
    \bench test & 3 & 38 $\to$ 77 & \ci{+1.7}{+1.5}{+2.0} & 58 $\to$ 25 & \ci{-1.4}{-2.0}{-0.8} \\
    \bench, new & 8 & 60 $\to$ 94 & \ci{+7.7}{+2.2}{+14.0} & 70 $\to$ 67 & \ci{-0.5}{-2.8}{+1.7} \\
    \divbench & 21 & 27 $\to$ 83 & \ci{+8.7}{+4.2}{+15.0} & 35 $\to$ 18 & \ci{-2.6}{-5.1}{-0.6} \\
    \impbench$^\ast$ & 7 & 30 $\to$ 95 & \ci{+14.1}{+10.5}{+17.5} & 43 $\to$ 25 & \ci{-3.9}{-8.9}{+1.8} \\
    \ffbench$^\ast$ & 5 & 3 $\to$ 99 & \ci{+7.1}{+5.9}{+9.6} & 23 $\to$ 43 & \ci{+1.6}{-0.4}{+4.6} \\
    \midrule
    all & 44 & 34 $\to$ 90 & \ci{+9.5}{+6.8}{+12.5} & 45 $\to$ 33 & \ci{-2.1}{-3.7}{-0.6} \\
    \bottomrule
  \end{tabular}}
  \caption{\textbf{Fillets at the junctions of parts designed without fillets.} Share (\%) of these junctions at
  which the submitted model has a concave blend of any radius, \base $\to$ method in pairs run side by side, and the
  mean paired difference in such junctions per episode (intervals resample parts). $^\ast$Registered as a
  descriptive analysis for review + list, and on \ffbench for \ours; all other entries post hoc, with the same
  reading.}
  \label{tab:supp-sharp}
\end{table}

\paragraph{Real parts and rounds.}
On the 96 real thin-walled parts of \cref{sec:supp-edges}, review + list ran once and is compared, as registered,
with a run of \base on the same endpoint and inputs (not side by side). It leaves out about as many blend faces as
\base (\ci{-0.88}{-2.66}{+1.07}) and adds more blends at sharp edges, by an amount that depends on the reference
run: \ci{+5.6}{+1.9}{+10.0} per episode against the registered reference, \ci{+2.8}{-1.2}{+7.1} against the
original run of \base. On \roundbench it misses 36 of the 444 rounds on outer edges, \oursedge none
(\ci{+0.25}{+0.10}{+0.43}).

\paragraph{Generic probes alone.}
\label{sec:supp-probes}
On the \bench test split, \probes makes as many junction errors as \base (663 and 615; \ci{+0.11}{-0.34}{+0.54} per
episode with both scans pooled and whole parts resampled; not a registered hypothesis). Because a comparison across
batches suggested a gain on \divbench, we registered a side-by-side test there (H21): \probes makes fewer junction
errors than \base. It is not supported: in 158 pairs on 79 parts the errors are 322 and 183,
\ci{-0.88}{-1.86}{+0.03} per episode (\mainscan scan \ci{-1.14}{-2.28}{-0.17}, \sparsescan scan
\ci{-0.62}{-1.95}{+0.65}). The difference sits on five parts (153 errors against 6), 98 of them in four episodes in
which \base leaves out all or most fillets of the part; on the other 74 parts the errors are 169 and 177. Run time
is the same (9.4 and 9.6 minutes), and \probes does not fillet sharp designs more (22\% of their junctions against
33\%). The same comparison on the impellers, descriptive as registered, gives 125 and 142 errors on \impbench
(\ci{+0.35}{-1.21}{+1.83}) and 30 and 25 on \ffbench (\ci{-0.22}{-1.57}{+1.52}). On no test set, then, do the
generic probes bring a detectable gain; on \divbench the test cannot exclude one that is confined to a few parts.

\paragraph{Reading.}
As registered, review + list does not replace \ours: it removes junction errors as well, but it is slower, fillets
sharp designs and misses rounds on outer edges. We keep \ours as the method and report these tests as the evidence
for what the junction evidence adds to the review.

\section{Edge evidence and real parts (Sec.~\ref{sec:edges})}
\label{sec:supp-edges}

Half of the blend faces of the \abctw test parts are convex rounds on outer edges, against 0.3\% on \bench. The
junction tool reports nothing on them and can take them for scanner blur: on one real part with 96 edge rounds of
1.3 units, the tool read a blur of 1.2 units instead of the usual 0.5 from a candidate with sharp edges, told the
agent that scan radii below 2 units mean sharp, and the agent kept the rounds sharp. \oursedge
(\cref{sec:supp-method}) addresses both. Every other result in the paper uses \ours.

\paragraph{Registered tests.}
Before any test job was generated we froze the tool and registered two primary hypotheses and a secondary one:
\oursedge misses fewer convex rounds per episode than \base on the \roundbench test split (H11), and fewer blend
faces on the 96 real thin-walled parts (H12) and, secondary, on the 40 real solid parts of \cref{sec:supp-general}
(H13). Missing blend faces are scored as in \cref{sec:supp-bench}. We also count blends added at sharp ground-truth
edges outside junctions (the candidate has a surface within $15^\circ$ of the edge's outward bisector within 2
units, and the edge lies at least 0.3 units off it) and junction errors. Pairs are (part, scan) with both models
structurally correct, seed 0, both scans pooled; intervals resample whole parts. The three configurations of an
input ran next to each other on one API endpoint.

\begin{table*}[t]
  \centering
  \footnotesize
  \setlength{\tabcolsep}{3.2pt}
  \resizebox{\linewidth}{!}{%
  \begin{tabular}{@{}llrccc@{}}
    \toprule
    test set & per episode & pairs & \base$\to$\oursedge & \ours$\to$\oursedge & \base$\to$\ours \\
    \midrule
    \roundbench, 72 parts & missing convex rounds (H11) & 144 & 22$\to$\textbf{0}\; \ci{\mathbf{-0.15}}{-0.31}{-0.03} & 82$\to$0\; \ci{-0.57}{-0.83}{-0.33} & 22$\to$82\; \ci{+0.42}{+0.21}{+0.65} \\
    & missing blend faces & & 555$\to$267\; \ci{-2.00}{-4.85}{+0.32} & 231$\to$267\; \ci{+0.25}{-0.79}{+1.55} & 555$\to$231\; \ci{-2.25}{-4.88}{-0.43} \\
    & blends added at sharp edges & & 92$\to$42\; \ci{-0.35}{-0.92}{+0.15} & 11$\to$42\; \ci{+0.22}{-0.04}{+0.53} & 92$\to$11\; \ci{-0.56}{-1.25}{-0.08} \\
    & junction errors & & 126$\to$35\; \ci{-0.63}{-1.15}{-0.16} & 33$\to$35\; \ci{+0.01}{-0.22}{+0.26} & 126$\to$33\; \ci{-0.65}{-1.10}{-0.26} \\
    \midrule
    real thin-walled, 96 parts & missing blend faces (H12) & 173 & 966$\to$\textbf{782}\; \ci{\mathbf{-1.06}}{-2.01}{-0.25} & 1086$\to$782\; \ci{-1.74}{-3.62}{-0.30} & 969$\to$1061\; \ci{+0.52}{-0.92}{+2.25} \\
    & blends added at sharp edges & & 1673$\to$1629\; \ci{-0.25}{-3.31}{+2.82} & 1441$\to$1629\; \ci{+1.07}{-0.59}{+3.10} & 1695$\to$1451\; \ci{-1.38}{-3.98}{+1.01} \\
    & junction errors & & 672$\to$671\; \ci{-0.01}{-0.59}{+0.59} & 938$\to$671\; \ci{-1.53}{-4.08}{+0.28} & 679$\to$944\; \ci{+1.50}{-0.26}{+3.99} \\
    \midrule
    real solid, 40 parts & missing blend faces (H13) & 68 & 330$\to$208\; \ci{-1.79}{-5.79}{+1.79} & 241$\to$208\; \ci{-0.49}{-2.96}{+2.38} & 398$\to$300\; \ci{-1.42}{-3.36}{-0.21} \\
    & blends added at sharp edges & & 192$\to$320\; \ci{+1.88}{-1.24}{+5.78} & 163$\to$327\; \ci{+2.41}{+0.23}{+5.10} & 193$\to$164\; \ci{-0.42}{-1.88}{+1.20} \\
    \bottomrule
  \end{tabular}}
  \caption{\textbf{Edge evidence: registered tests} (bold: registered primary comparisons). Totals over the pairs and
  mean difference per episode with a 95\% interval that resamples whole parts; pairs (part, scan) with both models
  structurally correct, both scans pooled, seed 0. \emph{pairs} is for \base$\to$\oursedge; the other comparisons
  have up to four more.}
  \label{tab:supp-edges}
\end{table*}

\paragraph{Results.}
H11 and H12 hold, H13 does not (\cref{tab:supp-edges}). On \roundbench, \oursedge misses none of 444 rounds, \base 22
and \ours 82: the frozen tool misses rounds more often than the agent without it, the side effect of the blind spot
above. The extension removes it and keeps the junction errors of \ours. On the real parts the reduction holds under
each scan (\mainscan \ci{-0.81}{-1.56}{-0.17}, \sparsescan \ci{-1.31}{-2.84}{-0.06}). It is concentrated on few
parts: 17 of the 90 improve and 11 get worse, and three give 121 of the 184 fewer misses. Median wall-clock time per
episode is 11.4, 12.3 and 13.3 minutes (\base, \ours, \oursedge). On the solid parts the differences come from a few
pairs in which one agent leaves out most blends of a part, in both directions. There \oursedge also adds more
blends at sharp edges than \ours: nine of the 40 parts have chamfers, which the tool does not know; in a section a
chamfer 1--3 units wide reads like a round of similar size, so the tool reports a missing round and the agent
replaces the chamfer by a round (163 of the added blends lie at chamfer edges, against 49 for \base; post hoc).

\paragraph{Replication and a stricter reading.}
Registered after the test above and before its runs, two further runs of \base and \oursedge on the same inputs (768
episodes) replicate H12, with no detectable change in blends added at sharp edges (\ci{-0.06}{-1.69}{+1.43}) or in
junction errors (\ci{-0.77}{-1.83}{+0.07}; \cref{tab:supp-strict}). Over all three runs 28 of the 90 parts improve
and 16 get worse, and the median time per episode is 13.5 and 15.5 minutes. The registered test counts a blend face as recovered when about half of
its samples find a matching normal, which a chamfer of the same size also achieves (\cref{sec:supp-bench}). Chamfers
do not explain the gain: 7 of the 192 programs of either agent contain one. But the result depends on how complete a
blend must be (post hoc): requiring 90\% of the samples, the first run shows no detectable difference, whereas the
two further runs and all three together do.

\begin{table}[t]
  \centering
  \footnotesize
  \setlength{\tabcolsep}{3pt}
  \begin{tabular}{@{}lcc@{}}
    \toprule
    runs (pairs) & registered test & strict test (90\%) \\
    \midrule
    first (173) & 966$\to$782 & 1{,}372$\to$1{,}333 \\
    & \ci{-1.06}{-2.01}{-0.25} & \ci{-0.23}{-1.40}{+0.93} \\
    two further (350) & 2{,}258$\to$1{,}767 & 3{,}166$\to$2{,}565 \\
    & \ci{-1.40}{-2.61}{-0.41} & \ci{-1.72}{-3.05}{-0.56} \\
    all three (523) & \ci{-1.29}{-2.35}{-0.40} & \ci{-1.22}{-2.31}{-0.31} \\
    \bottomrule
  \end{tabular}
  \caption{\textbf{Missed blend faces on the 96 real parts, \base$\to$\oursedge}: totals and mean difference per
  episode. The first run and the two further runs were registered separately; the strict test is post hoc.}
  \label{tab:supp-strict}
\end{table}

\paragraph{Blind check by two authors.}
\label{sec:supp-blindblends}
The blend-face test is a proxy. We therefore had people look at what it counts on the real parts, and fixed the
sampling, the labels, the analysis and the reading of each outcome before any label existed. From the faces that
the test counts as missed by \base and recovered by \oursedge over the three runs (971, on 36 parts) we sampled 30,
from those the other way (296) 15, at most two per part, and made one card for the model of each agent; 20 further
cards show a face that both agents miss or both recover. A card has two sections across the blend (design and
model), renderings of both and the model coloured by its distance to the design; it shows neither the method nor
the test's verdict, and the cards are shuffled. Two authors labelled all 110 cards independently as a round of
similar size, a round of clearly different size, a chamfer, a polygonal approximation, a sharp edge, no
corresponding edge, or unclear; their labels coincide on 103 cards (Cohen's $\kappa=0.91$).

\begin{figure*}[t]
  \centering
  \includegraphics[width=0.74\linewidth]{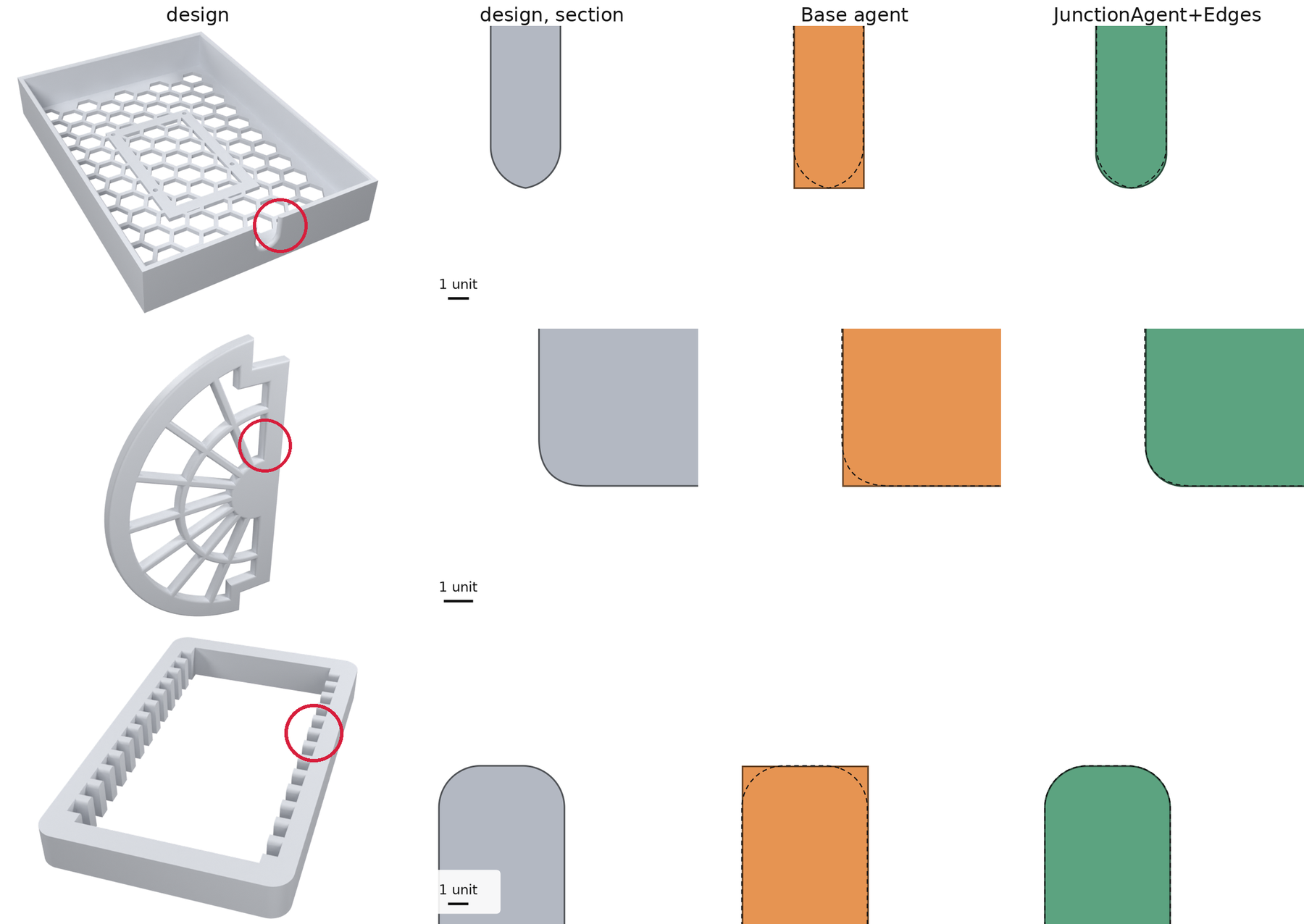}
  \caption{\textbf{Blends recovered with edge evidence on real parts.} Three further blend faces, as in
  \cref{fig:realsec}, that the registered test counts as missed by \base and recovered by \oursedge, and that both
  reviewers of the blind check confirmed (\base: a sharp edge; \oursedge: a round of similar size). Left: the design
  with the place circled. Right: the design and both models cut across the blend (dashed: the design). The five cases
  were chosen for illustration among the 18 confirmed gains; a third of the sampled differences are not real (text).}
  \label{fig:supp-realsec}
\end{figure*}

None of the 56 clear cards that the test counts as recovered is a chamfer or a polygonal approximation; 46 are
rounds. Of the 29 clear faces sampled as gains, the difference is real for 18 (\cref{fig:realsec,fig:supp-realsec}):
the model of \base has no round and that of \oursedge has one, of similar size for 12 or 13. For the other 11 the
two models are alike, six times both with a round that the test missed on concave faces at angles of
13--17$^\circ$, just above its threshold of 12$^\circ$. Of the 15 faces sampled as losses the difference is real for
10. No difference is reversed. The check thus supports the direction of the sampled differences and shows that they
are not chamfers; it also shows that about a third of the differences the test counts, in either direction, are not
differences in the blend. The cards are not a probability sample of faces or parts, so the check does not give a
corrected size of the gain. By the registered count both agents also add a blend at 5\% of the sharp edges of these
parts, and edge evidence does not change it.

\begin{figure*}[t]
  \centering
  \includegraphics[width=0.62\linewidth]{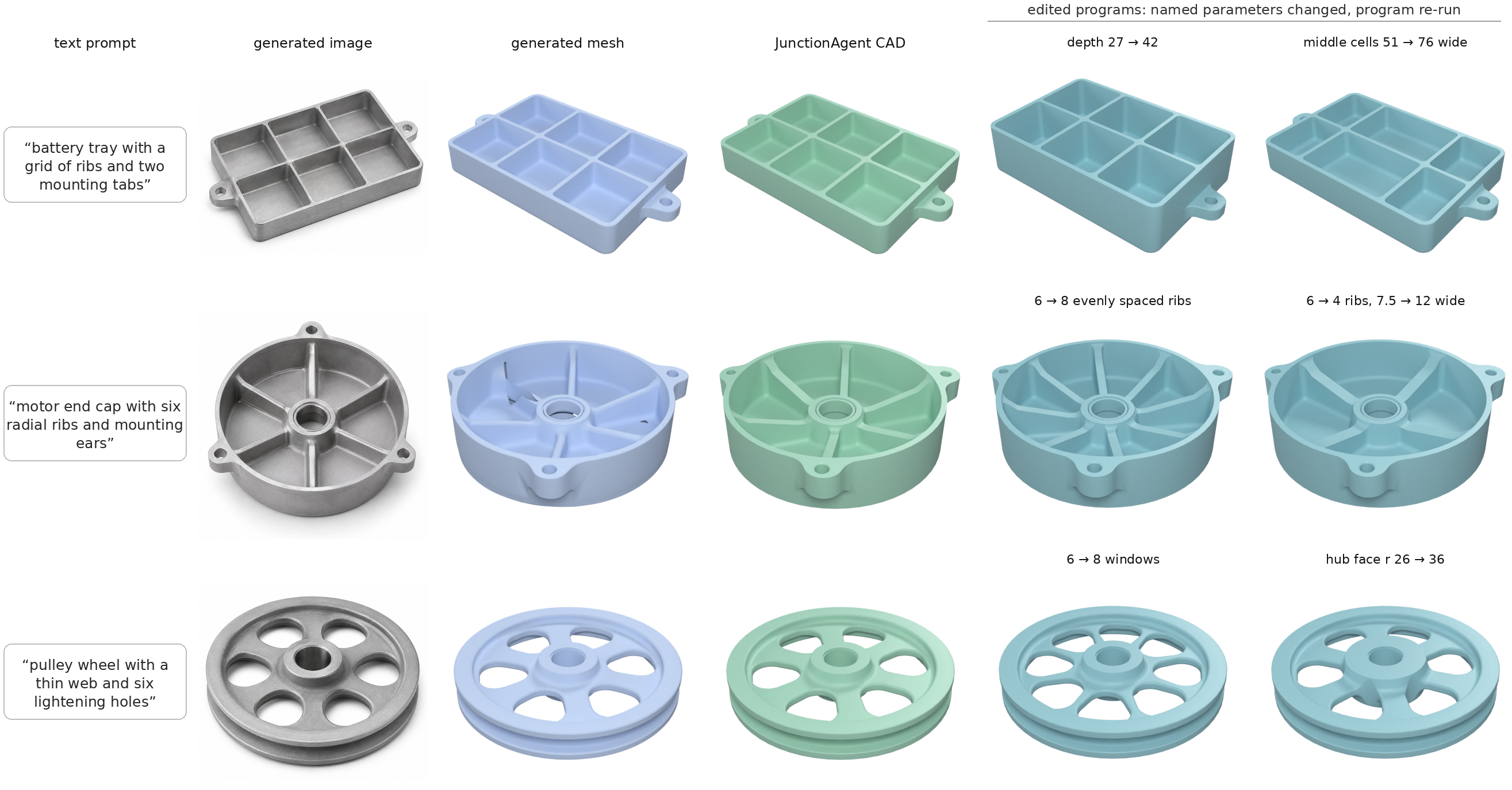}
  \caption{\textbf{Text $\to$ image $\to$ mesh $\to$ editable CAD.} Per row: the prompt, the image
  \texttt{gpt-image-2} drew, the TRELLIS.2 mesh, \ours's program executed, and two edits of it (named parameters
  changed as labelled, program re-run). There is no ground truth: the models follow the generated meshes, including
  what the generator invented, \eg the pulley's triangular windows.}
  \label{fig:supp-beyond}
\end{figure*}

\section{Beyond scans: generated meshes}
\label{sec:supp-beyond}

For a qualitative look beyond the benchmark we wrote one-line descriptions of twelve thin-walled parts, drew each
with an off-the-shelf text-to-image model (\texttt{gpt-image-2}), lifted ten of the images to meshes with
TRELLIS.2~\cite{xiang2025trellis2}, and ran \base and \ours unchanged. All 20 episodes submitted a single valid
solid. The junction tool runs on generated meshes as it is and measures radii that match their surfaces, but where
the generator leaves a surface wavy it reports local misfits, which the agent rightly ignores. Of 22 attempted edits
of named parameters, 15 gave a valid variant; the others failed where a fillet no longer fits. Without ground truth
this is a demonstration, not a measurement.

\end{document}